%% file: paper.tex
\def\NamedVersion{1}
\documentclass{article}
\usepackage[T1]{fontenc}
\usepackage{booktabs,graphicx,amsmath,amssymb,hyperref}
\ifdefined\NamedVersion
\usepackage[preprint]{icml2027}
\else
\usepackage{icml2027}
\fi

\newcommand{\progidx}{\texorpdfstring{PCLI\ensuremath{^{\dagger}}}{PCLI†}}
\newcommand{\Top}{\operatorname{Top}}
\newcommand{\Var}{\operatorname{Var}}

\makeatletter\input{defs}\makeatother
\icmltitlerunning{PCLI: A Progressively Compensated Linear Indexer}
\begin{document}
\twocolumn[
\icmltitle{PCLI: A Progressively Compensated Linear Indexer for Sparse Attention}
\begin{icmlauthorlist}
\icmlauthor{Gramsci Li}{bupt}
\icmlauthor{Heng Xu}{chitu}
\icmlauthor{Lele Yang}{bupt}
\icmlauthor{Zhu Meng}{bupt}
\icmlauthor{Fei Su}{bupt}
\icmlauthor{Zhicheng Zhao}{bupt}
\end{icmlauthorlist}
\icmlaffiliation{bupt}{Beijing University of Posts and Telecommunications, Beijing, China}
\icmlaffiliation{chitu}{Qingcheng.ai, Beijing, China}
\icmlcorrespondingauthor{Gramsci Li}{gramsci@bupt.edu.cn}
\icmlkeywords{Sparse attention, long-context inference, candidate selection}
\vskip 0.3in
]
\printAffiliationsAndNotice{}
\begin{abstract}
\input{abstract}
\end{abstract}

\section{Introduction}
In learned sparse attention, each query attends to a small subset of the prefix, but the indexer may score every key with dozens of heads \citep{dsa,glm53}. Sharing a key across heads makes it possible to combine their linear contributions in one dot product. A separate rectifier on each head complicates this reduction because the active heads vary with the key.

A linear scan can narrow the search before the original indexer reranks the survivors. The choice is when to restore each nonlinear term. Evaluating it early can rescue a key that the linear scan would discard. Delaying it until the pool shrinks frees enough work to rerank more keys. Even with identical heads and computation, the two schedules can return different positions.

Our Progressively Compensated Linear Indexer (\pc{}) weights each head by its activation frequency on earlier candidates. Its progressive variant (\pd{}) ranks the missing nonlinear terms by how much they change score differences across keys. The ranking sets both the head order and the candidate widths. Each query keeps its own shortlist, even when consecutive queries reside on different devices.

We isolate the effect of scheduling by replaying the same queries with alternative placements of the same heads. On GLM-5.3, dividing a single correction into two rounds reduces attention output error on all 156 inputs at fixed work. On DeepSeek-V3.2, most missed keys disappear during the initial scan. On both DeepSeek collections, widening the first pool to 32,768 yields lower error at lower index work than forcing eight heads per round at 24,576.

\section{Related Work}
Sparse attention can reduce search by organizing keys into blocks \citep{nsa,hisa}, sharing proposals across queries \citep{pivot,liger,groupindex}, or reusing selections across layers \citep{indexcache}. Bounds on key blocks support early rejection \citep{dosa}, and coarse selection can reduce cache transfers in decoding \citep{twindex}. We study the cost of scoring keys during prefill, where each query has its own causal prefix.

LISA and Linear Indexer exploit the shared key to fuse signed queries \citep{lisa,linearidx}. LISA$^\dagger$ reranks a linear shortlist, while RISA restores selected nonlinear terms across the full prefix before direct selection \citep{resmisa}. MISA$^\dagger$ also routes heads before full reranking \citep{misa}. \ds{} estimates activation rates from probes and shares proposals among four queries \citep{dosapp}. Our method uses feedback from completed segments and can introduce additional heads after pruning. Budget allocation and kernel fusion offer further savings \citep{attnex,lite}.
\twocolumn[\figtop{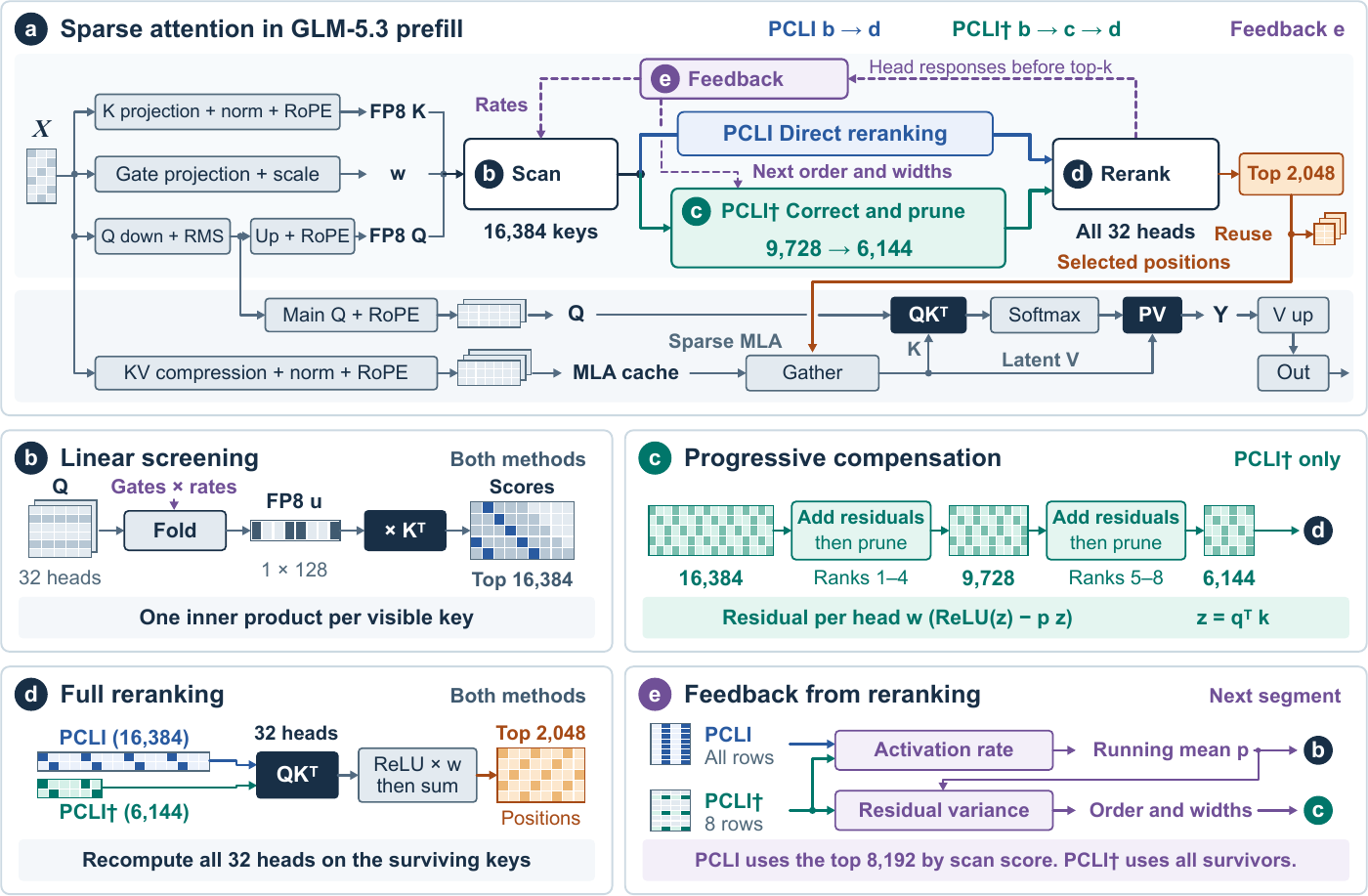}{fig:method}{\textbf{PCLI and its progressive variant.} (a) Both selectors return positions to the same sparse attention layer. (b) PCLI screens the prefix with one folded query and sends the shortlist directly to (d). (c) \pd{} first restores selected head responses in two rounds. (d) Both recompute all head scores on the surviving keys. (e) Dashed arrows carry statistics to the next segment. Widths illustrate a recorded \pd{} decision at GLM-5.3 layer 38. The direct path uses the same initial width at a higher cost.}]
\section{Method}
\label{sec:v1}
\subsection{Calibrated linear indexing}
For a single query, let $q_h\in\mathbb R^d$ and $w_h$ denote the index query and signed gate of head $h$. At position $i$ the index key $k_i$ is shared by all $H$ heads. The native score is
\begin{equation}
 s_i=\sum_{h=1}^H w_h[z_{hi}]_+,\qquad z_{hi}=q_h^\top k_i,
 \label{eq:native}
\end{equation}
where $[z]_+=\max(z,0)$. The $K$ highest scores determine which positions the main attention layer reads. That layer has its own queries, keys and values. Selection errors can therefore have very different effects on the output even at the same recall \citep{vatt,mass}.

For a fixed key, the rectifier multiplies $z_{hi}$ by its sign indicator $\mathbf{1}\{z_{hi}>0\}$. Replacing the indicator by a per-head frequency $p_h$ estimated on earlier candidates gives
\begin{equation}
 u=\sum_h w_hp_hq_h,\qquad a_i=\widetilde u^\top k_i,
 \label{eq:fold}
\end{equation}
where $\widetilde u$ is the stored approximation to $u$. Write $\Top_m(f,C)$ for the indices of the largest $m$ scores in $C$, clipped to its size. Given a visible prefix $\mathcal V$ of length $V$, \pc{} computes
\begin{equation}
 C_0=\Top_{B_0}(a,\mathcal V),\quad S=\Top_K(s,C_0).
\end{equation}
Figure~\ref{fig:method} shows this direct path in panels (b) and (d). The reranker already computes every head response on $C_0$. Counting positive responses on the highest-ranked candidates yields a calibration sample for subsequent queries.

Away from a zero inner product, the score gradient is
\begin{equation}
 \nabla_k s(k)=\sum_h w_h\mathbf{1}\{q_h^\top k>0\}q_h.
\end{equation}
The folded query estimates a local slope. A head may be inactive on most of the prefix yet fire near the selection boundary. We therefore estimate its slope from earlier shortlists.

\twocolumn[\figtop{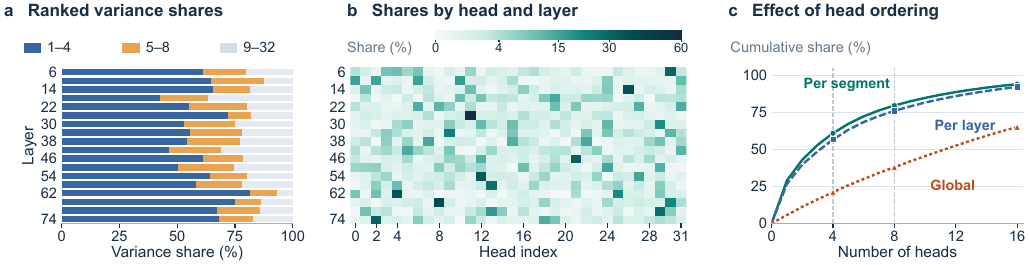}{fig:heads}{\textbf{Residual variance concentrates on different heads across layers.} We normalize head variances to sum to one at each of 31,212 GLM-5.3 decisions (initial width 16,384). (a) Mean shares by rank within each segment. (b) The same rows by head identity, with a square-root color scale. (c) Mean cumulative shares for three rankings fitted and evaluated on these decisions.}]
\subsection{Nonlinear residuals and ranking error}
Calibration improves on unit slopes across all five sources (Figure~\ref{fig:calibration}). Yet one slope cannot represent both signs of a head response. The missing term is
\begin{equation}
 r_{hi}=w_h\big([z_{hi}]_+-p_hz_{hi}\big).
 \label{eq:residual}
\end{equation}
For $p_h=1$ this simplifies to $w_h[-z_{hi}]_+$. Setting the slope to one therefore leaves an error whenever a negatively responding head has a nonzero gate. For keys with $a_i<a_j$, restoring this head reverses their order exactly when
\begin{equation}
 r_{hi}-r_{hj}>a_j-a_i.
 \label{eq:flip}
\end{equation}
A constant offset cannot affect the order. For two keys $I,J$ sampled independently and uniformly with replacement from one row's candidate pool,
\begin{equation}
 \mathbb E[(r_{hI}-r_{hJ})^2]=2\Var_I(r_{hI}).
 \label{eq:pair}
\end{equation}
We therefore average within-row variances over queries. Pooling across rows first would reward changes in the offset.

The leading four heads account for 42--81\% of this variance across layers (Figure~\ref{fig:heads}a). Their identities change. Head 4 dominates at layer 62, while head 2 dominates at layer 74 (panel b). A single global set of four captures at most 21.1\% on average. Allowing one set per layer raises this to 56.6\%, and reranking per segment to 60.9\% (panel c). The next four add 18.7 points. This suggests correcting the leading terms first and deferring the rest until fewer keys remain.

\subsection{Progressive compensation}
\label{sec:v2}
In Figure~\ref{fig:method}(c), \pd{} updates the score on a shrinking pool of keys. For a corrected set $A$, let $\hat s_i(A)=a_i+\sum_{h\in A}r_{hi}$. Subtracting each head's folded contribution avoids counting it twice. Ignoring accumulation error, the remaining discrepancy is
\begin{equation}
 s_i-\hat s_i(A)=(u-\widetilde u)^\top k_i+\sum_{h\notin A}r_{hi}.
 \label{eq:miss}
\end{equation}
A full score removes both errors on surviving keys. Which keys survive depends on the order of corrections.

Write $B_0$ for the initial width and $h_j$ for the number of previously unused heads applied before reducing the pool to $B_j$. For a prefix long enough to fill every pool, the scan, corrections and final scoring cost
\begin{equation}
 W=V+\sum_{j=1}^J h_j B_{j-1}+HB_J .
 \label{eq:cost}
\end{equation}
For two groups, applying both at once would cost an extra $h_2(B_0-B_1)$ inner products. At equal work the one-round policy can therefore rescore only
\begin{equation}
 B_{\rm one}=B_2-\frac{h_2}{H}(B_0-B_1)
 \label{eq:trade}
\end{equation}
keys, assuming feasible integral widths. The advantage in capacity vanishes if the intermediate cut removes no keys. A more aggressive cut buys more capacity but can remove a key that only the delayed group would have rescued. Variance ignores cross-head cancellation and proximity to the cutoff. Section~\ref{sec:intervene} tests the resulting schedule at equal work.
\par\smallskip\noindent\begin{minipage}{\linewidth}\centering
\includegraphics[width=\linewidth]{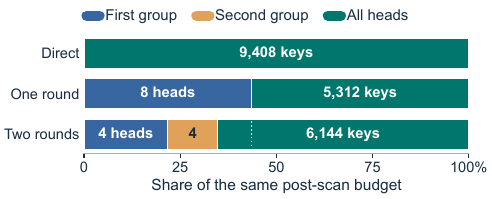}
\makeatletter\def\@captype{figure}\makeatother\caption{\textbf{A fixed budget after screening.} In this example, deferring four heads until 9,728 of 16,384 keys remain frees 832 more slots for full scoring. The dotted line marks the one-round split.}\label{fig:trade}\end{minipage}

\input{parallel}
\subsection{Scheduling with round-robin queries}
Round-robin PCP assigns query $t$ to rank $t\bmod N$ among $N$ ranks. Table~\ref{tab:pcp} distinguishes sharing a shortlist from sharing calibration statistics. With eight ranks, four adjacent queries in \ds{} have four owners. A key visible to all four but proposed only by row 1 can reach row 0 through their union. Grouping rows $0,8,16,24$ locally removes that path. To preserve the original grouping, the ranks must exchange information or move queries.

For \pd{}, the head order and widths are fixed before a segment begins. Given its visible keys, each row forms its own $C_0$. Each subsequent cut depends only on that row's surviving keys and the fixed schedule. Thus neither pruning nor reranking requires another current row's proposals. Only the next segment needs the updated statistics.

We initialize each layer's state on the first block of a request. For observed rows $T_b$ of segment $b$ with feedback pools $C_t$, compute
\begin{equation}
 \alpha_{bh}=\frac{1}{|T_b|}\sum_{t\in T_b}
 \frac{1}{|C_t|}\sum_{i\in C_t}\mathbf{1}\{z_{thi}>0\}.
\end{equation}
\pc{} samples the top linear candidates on every row. Later layers of \pd{} use the final pool on eight rows. Set $p_{1h}=\alpha_{1h}$ and for $b>1$ update
\begin{equation}
 p_{bh}=p_{b-1,h}+\frac{\alpha_{bh}-p_{b-1,h}}{b}.
 \label{eq:update}
\end{equation}

Use this slope on the latest segment to estimate
\begin{equation}
 v_{bh}=\frac{1}{|T_b|}\sum_{t\in T_b}
 \Var_{i\in C_t}\!\left[w_{th}([z_{thi}]_+-p_{bh}z_{thi})\right].
\end{equation}
Only $p$ averages across segments. In our eight-rank GLM replay, later writers broadcast $p$ and $v$ once per segment (Figure~\ref{fig:method}e). This payload contains $2H$ scalars regardless of prefix length (Appendix~\ref{app:pcp}).

Rank heads by $v_h=v_{bh}$, largest first. Take the shortest unused prefix $A_j$ covering fraction $\rho$ of remaining variance, capped at $m$ heads. The residual fraction is
\begin{equation}
 R_j=\frac{\sum_{h\notin A_1\cup\cdots\cup A_j}v_h}{\sum_h v_h}.
\end{equation}
We allocate a fraction $R_j$ of the initial slack $B_0-K$ to the next round. For alignment $g$ and floor $B_{\min}\ge K$, set
\begin{equation}
 B_j=\min\!\left(B_{j-1},\max\!\left[B_{\min},\,
 K+g\left\lceil\tfrac{(B_0-K)R_j}{g}\right\rceil\right]\right).
 \label{eq:width}
\end{equation}
In Figure~\ref{fig:method}, $R_1=0.517$ and $R_2=0.275$ give 9,728 and 6,144 keys at $g=512$. If all variances vanish, take one head per round in index order and set $R_j=0$. From $a_i^{(0)}=a_i$, update
\begin{align}
 a_i^{(j)}&=a_i^{(j-1)}+\sum_{h\in A_j}r_{hi},\quad i\in C_{j-1},\\
 C_j&=\Top_{B_j}(a^{(j)},C_{j-1}).
\end{align}
Return $\Top_K(s,C_J)$ using all heads to remove both errors in Eq.~\eqref{eq:miss} on the surviving keys. PCLI++ adds sliding-window key centering to \pd{} and restores each mean score before rectification (Section~\ref{sec:precision}).

\subsection{Early protection of sensitive heads}
\label{sec:protect}
A head that activates mainly on discarded keys may have low variance among survivors. To protect a set $P$ of such heads, exclude them from the fold and score them over the prefix,
\begin{equation}
 a_i^{P}=\widetilde u_{\bar P}^{\top} k_i+
 \sum_{h\in P}w_h[z_{hi}]_+ .
\end{equation}
This costs $(1+|P|)V$ products. At layers 0--2, \pd{} reranks directly. Only layer 2 uses a fixed protection list and incurs a separate calibration scan (Appendix~\ref{app:work}). Later writers use two rounds. Widening $B_0$ spends extra products on the first correction, whereas protecting another head scores every visible key. We trace each missed key to its first exclusion to distinguish errors at these cuts (Appendix~\ref{app:loss}).
\twocolumn[\figtop{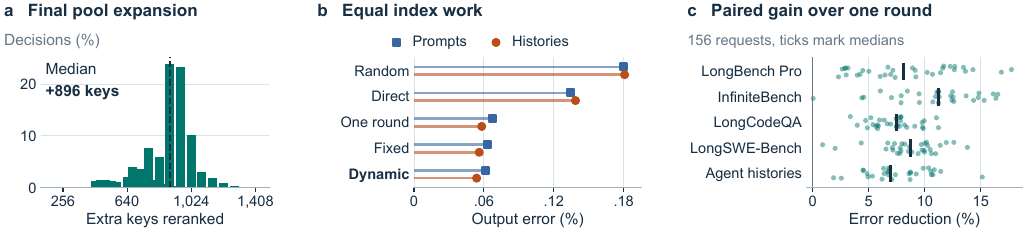}{fig:matched}{\textbf{What a second cut buys at equal work.} (a) Additional keys receiving all-head scores relative to one round. (b) Five policies on GLM-5.3 with common feedback. All spend 30.48\% of full index work on prompts and 45.60\% on histories. (c) Each point shows the relative reduction in output error for one request when the same heads are split across two rounds.}]
\section{Experiments}
\subsection{Experimental setup}
\label{sec:eval}
We replay prefill with SGLang \citep{sglang} on eight GPUs. The GLM replay distributes queries round-robin. GLM-5.3 has 32 index heads. Its 21 index-writing layers supply positions for 78 attention layers. DeepSeek-V3.2 uses 64 index heads and writes independently at all 61 layers \citep{dsa}. Both select 2,048 positions. Each forward pass keeps rotary position encoding and disables the additional Hadamard transform from the first layer onward. We call this full scorer \emph{native FP8}.

We retain complete requests of at least 65,536 tokens (Table~\ref{tab:data}). For GLM-5.3 we use 126 prompts from LongBench Pro, InfiniteBench, LongCodeQA and LongSWE-Bench, plus 30 agent histories. For DeepSeek-V3.2 we use 36 LongBench v2 prompts and 21 histories \citep{longbench,swe,verified,trajectories}.

For each row, let $S_*$ be the reference positions and $Y(S)$ the attention output before the final projection, using positions $S$. We hold hidden states, masks, attention queries and cached keys and values fixed, and sort positions before replay. Our metrics are
\begin{align}
 e(S)&=\frac{\|Y(S)-Y(S_*)\|_F}{\|Y(S_*)\|_F},\\
 \mathrm{recall}(S)&=\frac{|S\cap S_*|}{|S_*|}.
\end{align}
We average over rows and output layers within each request, then give each request equal weight. A reused selection incurs a single index cost but can perturb several outputs. All tables report relative errors in percent. The scheduling experiments use the full native FP8 selector as $S_*$. Section~\ref{sec:precision} and Appendix~\ref{app:risa} also report a full BF16 reference with FP32 accumulation. Model weights and the attention cache remain FP8.

Let $\work(c)$ be the total modeled inner products under configuration $c$, normalized by a full causal scan of the same inputs. Let $\err(c)$ be mean relative error. For the measured settings $\mathcal G_m$ of method $m$, we report
\begin{equation}
 W_m^*(\epsilon)=\min_{c\in\mathcal G_m:\,\err(c)\le\epsilon}\work(c).
 \label{eq:budget}
\end{equation}
One setting must serve a whole collection. Empty feasible sets are reported as unmet. Each \ds{} setting defines a target at the same scoring precision. We count full scoring for the initial block and incomplete tail. The target is an average, so a method can meet it even when individual requests regress.

\ds{} uses the previous block's native selections as history. We supply that history for free and count the actual candidate union for each query. Keys shared across queries require distinct scores. Appendix~\ref{app:work} gives the accounting.

We include every writing layer. Later writers of \pd{} use $\rho=1/2$, $m=4$, $g=512$ and $B_{\min}=3{,}072$. We sweep widths through 98,304. For \ds{} the first 12,288 keys in its permutation are seeds, and the proposal budget counts additional keys. We distinguish settings above the original proposal cap from the primary comparison.

\subsection{Matched computation on GLM-5.3}
\label{sec:intervene}
Figure~\ref{fig:matched} tests Eq.~\eqref{eq:trade} on 31,212 decisions in a separate GLM replay. All arms see the same past observations from \pd{}. We match post-scan work exactly, including the case in which the initial pool must shrink to leave enough keys for a valid final set (Appendix~\ref{app:heads}). Direct reranking spends the entire budget on full scores. The one-round control evaluates both groups on the initial pool before pruning. Relative to this control, splitting the same heads into two rounds reduces mean error by 8.57\% on prompts and 7.49\% on agent histories. The final pool grows by a median of 896 keys. Both controls have higher error on all 156 inputs. The fixed and random controls also split corrections into two rounds, but change the head order while preserving group sizes and widths.

\input{glm}
\input{deepseek}
\input{precision}
\section*{Impact Statement}
Mean error can hide the loss of a single critical passage. Deployment requires retrieval and generation tests.

\section*{AI Disclosure Statement}
OpenAI Codex assisted with research, implementation, literature review, figures, writing and draft review.

\clearpage
\bibliography{refs}
\bibliographystyle{icml2027}
\clearpage
\onecolumn
\appendix
\input{appendix}

\end{document}

%% file: defs.tex
\newcommand{\pc}{PCLI}
\newcommand{\pd}{\progidx}
\newcommand{\ds}{DoSA++}
\newcommand{\err}{\mathcal E}
\newcommand{\work}{\mathcal W}
\newcommand{\figtop}[3]{\begin{minipage}{\textwidth}\centering
\includegraphics[width=\linewidth]{figures/#1.pdf}
\def\@captype{figure}\caption{#3}\label{#2}\end{minipage}\vspace{10pt}}
\newcommand{\tabtop}[3]{\begin{minipage}{\textwidth}\centering\def\@captype{table}\caption{#2}\label{#1}
\small\renewcommand{\arraystretch}{1.12}#3\end{minipage}\vspace{9pt}}
\newcommand{\tbl}[3]{\par\medskip\noindent\tabtop{#1}{#2}{#3}\par}
\newcommand{\pic}[3]{\par\medskip\noindent\figtop{#1}{#2}{#3}\par}

%% file: abstract.tex
A linear approximation to a multihead sparse attention indexer reduces the cost of screening a long prefix, but any key discarded during screening is lost to the final scorer. We propose a Progressively Compensated Linear Indexer (PCLI) that estimates head activation rates on earlier candidates. Its progressive variant (PCLI$^\dagger$) restores nonlinear terms in order of their estimated contribution to pairwise score differences. Delaying some terms until the candidate pool shrinks allows more keys to receive full scores. In fixed-trajectory prefill replay on GLM-5.3, dividing the same heads into two rounds at equal index work reduces relative attention output error on all 156 inputs. Mean error falls by 8.57\% on prompts and 7.49\% on agent histories. On DeepSeek-V3.2, the initial scan accounts for most missed keys on LongBench v2. Widening the first pool from 24,576 to 32,768 keys gives lower error with fewer index products than forcing eight heads in each round at the smaller width.

%% file: parallel.tex
\twocolumn[\tabtop{tab:pcp}{\textbf{Round-robin prefill context parallelism (PCP).} Local means a query owner needs only its row, visible keys and prior state. Feedback passes between segments or blocks. We show later writers for \pd{} and PCLI++.}{
\renewcommand{\arraystretch}{1.08}
\setlength{\tabcolsep}{2pt}
\begin{tabular*}{\linewidth}{@{\extracolsep{\fill}}lllll@{}}
\toprule
Method & Initial scores & Refinement & \textbf{Round-robin PCP} & Feedback \\
\midrule
Full indexer & All heads & None & Local & None \\
LISA / LISA$^\dagger$ & Signed fold & None / all heads & Local & None \\
MISA$^\dagger$ & Routed heads & All heads & Local & None \\
RISA & Fold + residuals & None & Local & None \\
RISA + rerank & Fold + residuals & All heads & Local & None \\
\ds{} & Probe fit & Four-row union, all heads & Exchange if split & Seed history \\
\midrule
\textbf{\pc{}} & Calibrated fold & All heads & Local & Rates \\
\textbf{\pd{}} / PCLI++ & Calibrated fold & Two cuts, then all heads & Local & Rates, variances \\
\bottomrule
\end{tabular*}}]

%% file: glm.tex
\twocolumn[\figtop{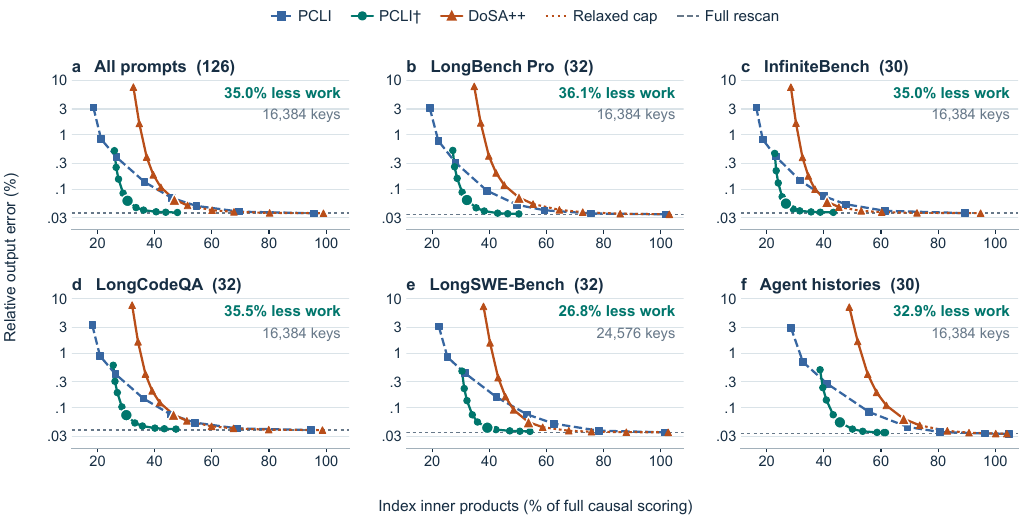}{fig:native}{\textbf{GLM-5.3 at matched output error.} Larger markers pair \ds{} at 12,288 proposals with the cheapest tested \pd{} width meeting its mean error. Each panel reports this width and its relative saving. Lines connect nondominated points within each family. Dotted extensions relax the \ds{} proposal cap. The horizontal line is a full FP8 rescan against native selection. Panel (a) pools (b)--(e).}]
\label{sec:results}
Random head order raises mean error above direct reranking on both collections. Ordering by residual variance and splitting the selected heads into two groups lowers error relative to a single correction by 0.00579 percentage points on prompts and 0.00435 on histories. Both paired intervals exclude zero (Appendix~\ref{app:heads}).

Figure~\ref{fig:heads}c suggests that a fixed ranking per layer might already capture much of the gain. To test this on unseen sources we fit a separate fixed order for each layer. We exclude the target source and overlapping repositories from fitting. Dynamic ordering has lower error on 71 of 126 main requests and 28 of 30 histories. The fixed order gives lower mean error on LongBench Pro and InfiniteBench. The clearest gain comes from splitting the same set of heads. These data leave open whether a single round with fewer, better chosen heads could do as well.

\subsection{Index work at matched mean output error}
Figure~\ref{fig:native} uses an independent replay. The PCLI variants update their own statistics, and \ds{} receives native history. At 12,288 proposals \ds{} spends 46.89\% of full work on the main collection and 67.91\% on histories. Its mean output errors are 0.06485\% and 0.06285\%. At an initial width of 16,384, \pd{} reaches 0.06174\% and 0.05395\%, saving \textbf{34.99\%} and \textbf{32.85\%} of the index products. These are the cheapest qualifying points on the tested grid.

Selecting the width on three static sources and evaluating the fourth yields the same choice in every fold. LongSWE-Bench misses its target by 0.00031 percentage points. The next width, 24,576, meets the target separately on all four sources. Leaving out one repository at a time on agent histories gives seven qualifying folds out of seven (Appendix~\ref{app:held}).

Widening the pool from 65,536 to 98,304 reduces main error from 0.03802\% to 0.03766\%, close to the 0.03644\% discrepancy between recomputed and native full scans.

To probe sensitivity to the first cut, we restore selected heads before pruning and rerank the same number of candidates (Table~\ref{tab:protected}). At layer 2, heads 21 and 4 reduce mean error on screened prompt rows from 0.516\% to 0.144\%. Adding heads 20 and 2 lowers it to 0.130\%. At layer 1 the tested pair leaves prompt error unchanged. The value of restoring a head early depends on the layer and on the input population.

A separate replay on 20 of these inputs compares LISA and RISA (Table~\ref{tab:risa-cap}). Only LISA$^\dagger$ fits direct RISA's cost on every request among the tested rerankers. Under the per-request limit set by reranking 16,384 RISA candidates, \pd{} at 49,152 achieves the lowest mean error.

%% file: deepseek.tex
\twocolumn[\figtop{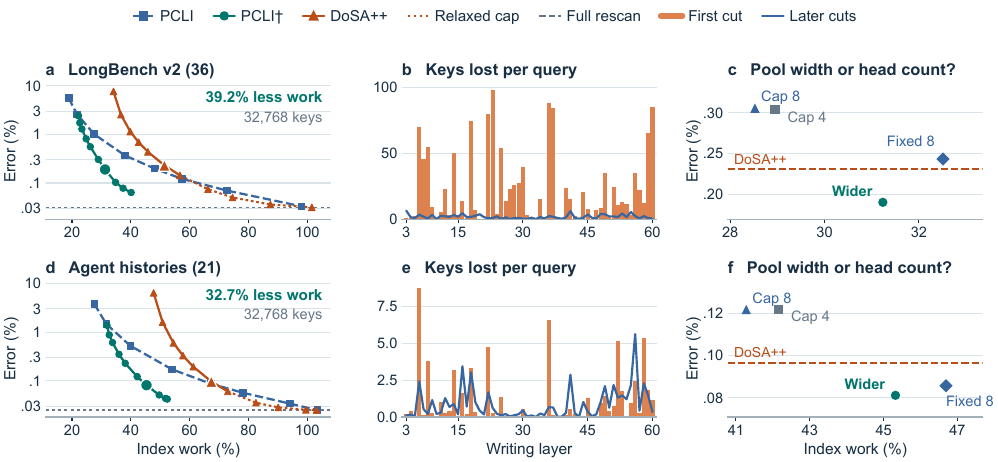}{fig:ds}{\textbf{Where DeepSeek-V3.2 loses keys.} Left, native FP8 frontiers as in Figure~\ref{fig:native}. Middle, first exclusions of keys in the recomputed top 2,048 at width 24,576. Right, increasing the head cap or forcing eight heads per round at that width versus widening to 32,768 with a cap of four. The dashed line marks the \ds{} target at 12,288 proposals.}]
\subsection{Transfer to DeepSeek-V3.2}
The progressive schedule needs a wider initial pool on DeepSeek-V3.2. At 24,576 candidates, \pd{} has mean error 0.30407\% on LongBench v2 and 0.12185\% on histories. The corresponding \ds{} targets at 12,288 proposals are 0.23111\% and 0.09640\%. Widening the pool to 32,768 meets both targets, saving \textbf{39.22\%} and \textbf{32.72\%} of the products (Figure~\ref{fig:ds}). Unlike GLM, the error at 98,304 on LongBench v2 remains about twice that of the recomputed full scorer.

One explanation is that a 64-head indexer needs more corrections than a 32-head indexer. Yet at 16,384 the eight largest head variances account for 80.5\% of their sum on DeepSeek and 79.6\% on GLM. Forcing eight heads in each round at fixed widths improves LongBench v2 error to 0.24317\% at 24,576. Allowing widths to adapt to this larger cap yields 0.30591\%. Neither meets the target.

To locate these errors, we trace the first exclusion of each key in the recomputed FP8 selection (Appendix~\ref{app:loss}). On LongBench v2 at 24,576 candidates, the initial cut of \pd{} loses 23.01 keys per screened query in layers 3--60, compared with 1.91 for the two later cuts combined (Figure~\ref{fig:ds}b). Increasing the number of heads after the first cut cannot recover those keys.

Widening the initial pool while retaining a four-head cap lowers both error and work relative to forcing eight heads at the smaller width (Figure~\ref{fig:ds}c,f). Later widths and feedback also change, so this comparison measures complete schedules.

A separate replay isolates the head cap from the width rule (Table~\ref{tab:cross}). At 24,576 keys on LongBench v2, raising the cap to eight while holding widths fixed changes error from 0.30415\% to 0.30172\%. Changing only the width rule raises error to 0.31250\%. The two decisions can offset one another.

At 32,768 keys, \pd{} improves on \ds{} at 12,288 proposals on 27 of 36 LongBench v2 requests and 19 of 21 histories (Table~\ref{tab:expci}). Leaving one repository out during width selection meets the target in five of six folds. The exception is a single Pylint request.

The savings depend on the target. With 32,768 proposals, \ds{} reaches an error that no tested \pd{} width matches on either collection. Direct \pc{} still qualifies, but costs more than \ds{} (Figure~\ref{fig:limits}).

\par\smallskip\noindent\begin{minipage}{\linewidth}\centering
\includegraphics[width=\linewidth]{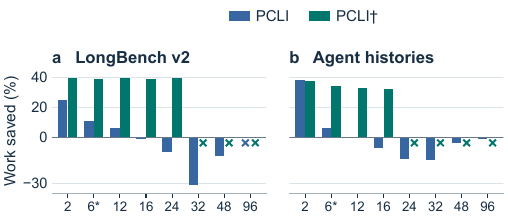}
\makeatletter\def\@captype{figure}\makeatother\caption{\textbf{DeepSeek across error targets.} Each pair shows savings over \ds{} at its own mean error. Horizontal labels give proposal counts in units of 1,024 ($6^*$ denotes 6,000). Crosses indicate unmet targets.}\label{fig:limits}\end{minipage}

%% file: precision.tex
\twocolumn[\figtop{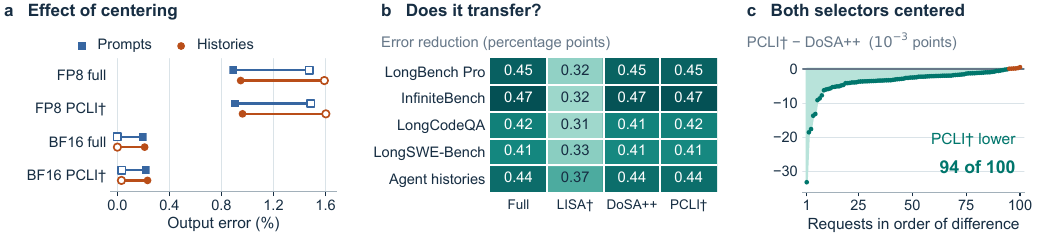}{fig:precision}{\textbf{Separating the key representation from the selector on GLM-5.3.} (a) Direct (open) and centered (filled) scores on screened rows of 156 requests against BF16 selection. (b) Reductions on 100 complete requests with FP8 scoring. (c) Per-request error differences after centering both methods, in thousandths of a percentage point. Budgets follow Table~\ref{tab:shared}.}]
\subsection{Sensitivity to index precision}
\label{sec:precision}
Quantizing an index key can change the sign of a head preactivation and hence the final set even when every key receives a full score. To isolate index arithmetic, we select the reference positions using the original post-RoPE BF16 queries and keys with FP32 accumulation. We keep the model trajectory and attention cache fixed. This measures the effect of converting BF16 index activations to FP8, without estimating the effect of quantizing model weights.

\textbf{Sliding-window centering.} A persistent channel offset consumes part of the range of a per-token FP8 scale. We therefore add causal key centering as an option to \pd{}. We denote the combination by PCLI++. For key $i$ in window $t$ let $\mu_{t-1}$ be the mean of the preceding complete window, with zero initialization. We store the quantized residual and restore the shared term before the rectifier,
\begin{equation}
 \hat z_{hi}=\tilde q_h^\top Q(k_i-\mu_{t-1})+\widehat{q_h^\top\mu_{t-1}}.
 \label{eq:center}
\end{equation}
Here $\tilde q_h$ and $Q$ denote a rounded query and the rounding operator. We use 512-key windows and two components per operand for the shared term. The offset varies between windows and can switch individual heads on or off. We therefore cannot drop it as one can drop a shared shift before softmax.

Figure~\ref{fig:precision}a separates quantization from pruning. Centering reduces full-scan FP8 error by 0.58519 percentage points on prompts. The reduction with progressive selection is 0.58270 points. With BF16 scoring, the original operands are already representable and rounding the residual instead increases error on all 156 requests. The channel bands persist under direct FP8 conversion and weaken in the residuals (Figure~\ref{fig:energy}).

\textbf{Shared preprocessing.} To compare selectors we apply Eq.~\eqref{eq:center} to every method in the paired replay, keeping the BF16 reference uncentered. On 100 balanced requests, centered \pd{} at 16,384 and centered \ds{} at 12,288 yield complete-request errors of 0.92526\% and 0.92879\%, respectively (Table~\ref{tab:shared}). At these settings the difference in error is small. The progressive schedule uses 33.37\% fewer index inner products, including the cost of restoring the means.

\section{Discussion and Conclusion}
The work estimates count index inner products. Sharing a key across four queries saves reads, while progressive selection requires additional reductions and partial sorts. For instance, if a kernel pads each partial scoring call to 16 heads, the equal-work example in Appendix~\ref{app:heads} changes from 301,056 products per policy to 432,128 for one round and 614,400 for two. A kernel that cannot exploit the small groups could reverse the work comparison. Our replay does not measure these costs or establish a latency advantage.

All comparisons reuse hidden states from a fixed forward pass. They measure the local effect of selection on attention outputs. Errors can propagate during generation, and a small mean can conceal the loss of an important passage. The models use different inputs. The layer-specific protection lists require evaluation on new workloads.

On GLM-5.3, splitting a correction into two rounds makes room for a wider final reranking at equal index work. On DeepSeek-V3.2, most missed keys on LongBench v2 disappear at the first cut. In this setting, a wider initial pool with fewer corrections per round improves both mean error and index work over the fixed eight-head schedule.

%% file: appendix.tex
\setlength{\tabcolsep}{3.5pt}
\section{Selection algorithm and implementation}
\label{app:algorithm}
\subsection{Initialization and causal masking}
We reset the state for each request and each index-writing layer. Complete blocks contain 16,384 queries, split into two consecutive segments of 8,192. The first block uses the full scorer at the index precision of the experiment. Its second segment also initializes the state for the first approximate block. If the final block is incomplete, every row in that block also uses the full scorer. A query can see only its causal prefix throughout calibration and selection.

To initialize the fold, we score 64 visible keys at zero-based positions $128j+(j\bmod 8)$ for $0\le j<64$. For each row let $D$ denote these positions and let $D'$ include every member scoring at least as high as the sixteenth highest score in $D$. The initial slope for each head is
\[
 p_h^{\rm probe}=\tfrac12\left(\frac{\sum_{i\in D}\mathbf 1\{z_{hi}>0\}}{|D|}
 +\frac{\sum_{i\in D'}\mathbf 1\{z_{hi}>0\}}{|D'|}\right).
\]
We use this fold to select the first calibration pool. Subsequent segments use Eq.~\eqref{eq:update}. In the probe control we repeat the estimator on each new row instead of using history. The unit-slope control sets every coefficient to one while retaining the original signed gates.

\subsection{Candidate selection and feedback}
\begin{enumerate}
\item For \pc{}, compute the calibrated score and rerank the first $B_0$ keys with Eq.~\eqref{eq:native}. All rows contribute to the frequency update, using the highest-ranked $\min(B_0,8192)$ keys of the linear scan.
\item For \pd{} at layers 0 through 2, keep up to 28,672 keys, capped at the prefix length at the end of the segment and masked per row. At layer 2 protect heads $(21,4,20,2)$ on GLM and $(10,46,49)$ on DeepSeek. Across these layers, the 8,192 highest unprotected scores per row supply the frequency update.
\item At later writing layers, order heads by decreasing $v_h$, breaking ties by increasing index. Set $\rho=1/2$, $m=4$, $g=512$ and $B_{\min}=3072$. Apply two rounds of Eq.~\eqref{eq:width} and recompute the full score on the final pool. The initialization pool has 8,192 keys. Subsequently the final pool supplies the observations.
\item For this last policy, observe the last query in each consecutive group of 1,024, giving eight feedback rows per segment. Each row contributes equally after masking. Broadcast the updated slope and head statistics for use in the next segment. Every row still contributes to evaluation.
\end{enumerate}

\subsection{Sufficient statistics}
For one head on one feedback row write $x=[z]_+$ and $y=[-z]_+$. Since $xy=0$, the variance needed after updating the slope is
\[
 v_{\rm row}=w^2\left((1-p)^2\overline{x^2}+p^2\overline{y^2}
 -\big((1-p)\bar x+p\bar y\big)^2\right).
\]
Bars denote means over visible feedback keys in this row. Four moments and a positive count per head therefore suffice. The replay evaluates the equivalent population variance directly. Computing the squared mean after combining rows would add variation between queries that has no bearing on their internal ranking.

\subsection{Round-robin query placement}
\label{app:pcp}
In our GLM replay, rank $r$ holds rows $8i+r$ (zero-based). We assume access to the causal prefix and exclude key distribution from this analysis. \pc{} and the early layers of \pd{} all-reduce $H$ activation counts. At later writers, offsets $1024j-1$ for $j=1,\ldots,8$ all fall on rank 7. It broadcasts $H$ rates and $H$ variances per segment and writer, with no candidate exchange between cuts.

\ds{} describes adjacent quartets \citep{dosapp}. Our replay gathers queries and gates, groups rows by gate count (Appendix~\ref{app:work}) and returns indices to the original owners. These groups can also span ranks. Table~\ref{tab:pcp} describes dependencies, not a lower bound on traffic. We add full reranking to RISA as a control. PCLI++ changes key representation without changing query placement.

\clearpage

\section{Evaluation protocol}
\label{app:data}
\tbl{tab:data}{Evaluation inputs. The agent histories form a separate collection. The last two rows use a different tokenizer and separate samples. Every input contains at least 65,536 tokens. Counts refer to complete requests.}{
\begin{tabular*}{\linewidth}{@{\extracolsep{\fill}}llrrr@{}}\toprule
Model & Input source & Requests & Shortest & Longest \\ \midrule
GLM-5.3 & LongBench Pro &32&99,612&142,235\\
& InfiniteBench &30&72,668&213,372\\
& LongCodeQA &32&68,326&209,468\\
& LongSWE-Bench &32&69,044&176,520\\
& SWE-bench Verified histories &30&66,621&98,758\\ \midrule
DeepSeek-V3.2 & LongBench v2 &36&67,632&161,888\\
& SWE-bench Verified histories &21&65,833&100,079\\ \bottomrule\end{tabular*}}
\subsection{Datasets and sampling}
Each sample is one complete formatted request. We keep token sequences fixed within a model. Table~\ref{tab:sources} identifies the public data sources.

\tbl{tab:sources}{Input provenance. The linked revisions identify public source collections. Counts refer to the replay sample, not the size of the original benchmark.}{
\begin{tabular*}{\linewidth}{@{\extracolsep{\fill}}llrl@{}}\toprule
Source & Data release & Count & Unit of evaluation\\\midrule
LongBench Pro & \href{https://huggingface.co/datasets/caskcsg/LongBench-Pro/tree/4996884deae51f5e5d23c88da9d857fc54e5fa15}{caskcsg/LongBench-Pro} &32 & Complete prompt\\
InfiniteBench & \href{https://huggingface.co/datasets/xinrongzhang2022/InfiniteBench/tree/90f0394333616266d9fe85824ceaf505093cbaa5}{xinrongzhang2022/InfiniteBench} &30 & Complete prompt\\
LongCodeQA & \href{https://huggingface.co/datasets/Steefano/LCB/tree/989d5eff750d65a72c522e47f8f745ef2e22906b}{Steefano/LCB} &32 & Code question with context\\
LongSWE-Bench & \href{https://huggingface.co/datasets/Steefano/LCB/tree/989d5eff750d65a72c522e47f8f745ef2e22906b}{Steefano/LCB} &32 & Static issue with context\\
SWE-bench Verified & \citet{trajectories} and \href{https://huggingface.co/datasets/tarsur385/swebench-verified-trajectories/tree/773748a7c1222e8a642a7059821498e14293562a}{tarsur385} &30 & Recorded agent history\\
\bottomrule\end{tabular*}}

The original budget sweep, equal-work interventions and expanded grid use separate forward passes. We use the original native FP8 evaluation for the following overlap checks, the stratified intervals in Appendix~\ref{app:paired} and the reference change in Appendix~\ref{app:centering}. The GLM precision frontiers use the original FP8 pass and a separate BF16 scoring pass. The native FP8 frontiers use the expanded grid. The DeepSeek factorial comparison uses a separate pass with its own paired baselines. No request from a second pass is counted as an additional input.
For an agent history we use the prefix ending before a recorded model response. This includes the preceding tool results. A static issue and an agent history can concern the same underlying bug. Three issue identifiers occur in both GLM collections. We report the collections separately. Removing those issues from both gives mean differences of $-0.00326$ and $-0.00832$ percentage points for \pd{} at 16,384 relative to \ds{} at 12,288.

\subsection{Development overlap and replay validation}
The GLM sample has no identical token sequence in the 26 inputs previously used to identify heads. Eight of the 30 histories nevertheless share issue identifiers with that earlier sample. On the remaining 22 histories, mean relative error is 0.05358\% for \pd{} and 0.06138\% for \ds{}. Protecting the first two heads on the layer-2 list reduces the screened-row error from 0.19069\% to 0.14531\%. Protecting all four gives 0.14451\%. This restriction checks the dependence on issue identity. It does not rule out common repositories or similar trajectories.

We retain FP8 weights and cache entries. For GLM, layers 0, 1 and 2 write independently. Subsequent writers start at layer 6 and recur every four layers through layer 74. Rotary position encoding is active in the forward pass, with no additional Hadamard rotation. We check the request hash, the active path on each of eight ranks, the writing layers and all output layers. Prefix reuse across requests is disabled. A comparison reuses the native forward pass and changes only the positions supplied to the replayed attention calculation. The reference for the next layer always comes from the original trajectory.

\clearpage

\subsection{Index computation}
\label{app:work}
We sum visible prefix lengths over all requests, queries and writing layers and multiply by the number of heads to obtain the full-scan denominator. Each product spans 128 channels. The numerator includes native fallback, initialization of the feedback pool, probe scores, scans, corrections and final scoring. We count a selected position once per evaluating query and head. Only query--key products enter this metric. Sorting, scalar arithmetic, covariance estimation, communication and data movement are outside its scope. The separate scheduling ablation charges all additional query--key scores on its observed rows.

\paragraph{Shared proposals in \ds{}.}
Our reproduction groups rows by the number of positive gates, with boundaries at $7H/16$, $8H/16$ and $10H/16$. In each group of four, two rows obtain global coefficients from 512 probes each. Each of the other two rows uses four local sets of 512 probes over successive quarters. The four local scans cover one prefix in total per row. A 512-bin histogram over a sample of 4,096 scores estimates the proposal cutoff. The previous block's last 1,536 rows supply the history used to rank seed keys.

Let $D_t$ be the proposed nonseed keys of row $t$, $S$ the 12,288 seeds and $U$ the union of nonseed proposals visible to all four rows. For a group $G$ the complete scoring cost is
\[
 H\sum_{t\in G}|S\cup U\cup D_t|
   =H\left(4|S\cup U|+\sum_{t\in G}|D_t\setminus(S\cup U)|\right).
\]
A shared key can be loaded once and still participates in four different scores. Masking excludes future keys, although another query in the group can influence which visible keys are proposed. Across 18,207 block and layer records in the intervention run, at a proposal target of 12,288 the mean row contains 12,288 seeds, 12,394.50 additional common keys and 4.23 private keys. This yields 24,686.73 complete scores. The sweep charges the measured union at each setting.

We count one folded score per visible nonseed key, plus the all-head calibration probes and the measured union. Histogram samples are taken from the scan, so reuse of their scores costs no additional products. The auxiliary seed-only control omits the probes and scan. For proposal targets up to 16,384 we retain the per-row limit on proposals before sharing. For larger targets we explicitly relax that limit. These points characterize an extension of our reproduction.

\paragraph{Causal masking and calibration.}
For a segment of $B$ queries following a prefix of length $s$, the number of valid products for one head with cutoff $b$ is
\[
 C_s(b)=\sum_{i=1}^B\min(b,s+i)=ts+\frac{t(t+1)}{2}+(B-t)b,
 \qquad t=\min(B,\max(0,b-s)).
\]
We apply this expression at each cut. The initial segment includes probes, the folded scan and calibration products. On later segments we reuse head responses on surviving keys for feedback. At layer 2 we separately count the unprotected scan and $8192H$ calibration products per screened query because their overlap with the protected pool is unknown. This charge applies only to selectors that use the layer-2 exception list.

For PCLI++ the mean-restoration term incurs four products per head and window. We count all window means passed to the current block, including the zero initialization. We charge separate products for the folded scan, each restored head and each final head. A method can exceed the cost of full scoring when the final pool is as large as the visible prefix. We retain such points for diagnosing the ends of the curves and exclude dominated points from the connecting lines. The full selector evaluated against its own positions has zero error by construction.

\subsection{Locating selection errors}\label{app:loss}
For a diagnostic on a fixed query, let $T$ be the top $K$ under a recomputed full score and let $C_j$ be the survivors of cut $j$. Write $C_{-1}$ for the visible prefix. The number of newly lost target keys is
\[
 L_j=|T\cap(C_{j-1}\setminus C_j)|.
\]
Since the pools are nested, $\sum_{j=0}^{J}L_j=K-|T\cap C_J|$ whenever the prefix has at least $K$ keys. Each lost key contributes once. The full scorer can correct the order among survivors but cannot decrease this sum. We compute these counts offline to distinguish an initial pool that is too narrow from errors introduced by the later cuts. The counts give each key equal weight, so we evaluate attention output error separately.

\clearpage

\input{budgettables}
\input{targetsummary}
\clearpage
\input{transfer}
\clearpage
\subsection{Per-request variation in the original sweep}
\label{app:paired}
For each input we subtract the error of \ds{} at 12,288 from that of \pd{} at 16,384. We resample groups of paired requests 4,000 times, keeping requests from the same repository together when repository identifiers are available. Other requests form individual groups. We use the central 95\% of the resampled mean differences as a descriptive interval. The history collection contains only seven repository groups. Uncertainty over new repositories may be larger than these intervals suggest.

\tbl{tab:paired}{Original full-request GLM sweep. Errors are percentages and differences are percentage points. Wins count requests with both lower error and fewer useful products. The last three rows partition the main collection by natural length, in units of 1,024 tokens with exclusive upper limits.}{
\input{paired}}

The interval excludes zero in each of the three length groups. These are different requests, so differences between groups cannot identify the effect of increasing length with content fixed. On LongCodeQA the mean difference favors progressive compensation, but the upper endpoint is just above zero. The interval for LongSWE-Bench contains larger effects of either sign. A single pooled comparison would not show these two uncertainties.

\tbl{tab:tails}{Distribution of per-request mean error (\%). P90, P95 and P99 are empirical percentiles of request means. They do not describe individual query errors.}{
\input{tails}}

The main-collection median and 90th percentile favor the 16,384 setting over \ds{} at 12,288. The maximum goes in the opposite direction (0.23395\% versus 0.22930\%). Matching mean output error therefore offers no worst-case guarantee. On the 30 histories, very high percentiles depend on a handful of inputs and should be read together with the observed maximum.

\clearpage

\subsection{Layerwise error ratios}
\label{app:layers}
\pic{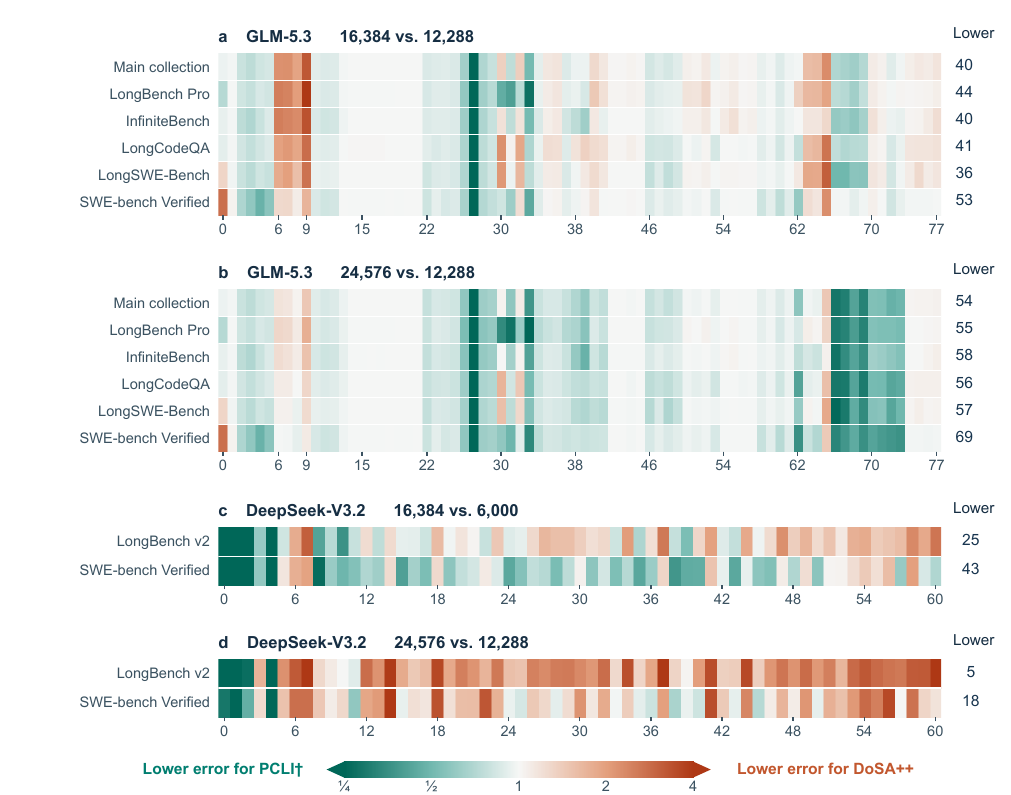}{fig:layers}{Each cell gives the ratio of mean relative output errors, \pd{} divided by \ds{}, for one output layer and one collection. Horizontal coordinates are zero-based output layers. Color is logarithmic, with saturation below one quarter or above four. White indicates parity. The last column counts layers with lower error under \pd{} out of 78 on GLM and 61 on DeepSeek. Titles give the two initial budgets in the same order as the ratio.}

On GLM, the 16,384 configuration has lower mean error in 40 of 78 output layers on the main collection and 53 on histories. Among the four main sources, layer 9 has the largest absolute excess in error in every case. On the pooled main sample this excess is 0.13687 percentage points. Increasing the budget to 24,576 reduces the layer-9 gap to 0.02842 points. The number of favorable layers rises to 54 on the main collection and 69 on histories. The histories' largest excess remains at layer 0, whose width policy is independent of this budget.

DeepSeek presents a different distribution. At the looser target the aggregate result favors \pd{} on LongBench v2, yet only 25 of 61 layers do. At the stringent target, layer 6 has the largest absolute excess on both collections, 0.78628 and 0.61045 percentage points. Removing early layers or changing the reference would therefore answer a different question. All principal comparisons include every layer.

The color scale weights equal ratios equally. The aggregate error instead averages the original per-layer errors. An improvement on a layer with large absolute error can dominate many small regressions. In GLM a selector's decision can be reused at multiple layers, so adjacent cells need not represent independent decisions.

\clearpage
\section{GLM-5.3 ablations and comparisons}
\label{app:heads}
Figure~\ref{fig:trade} matches the post-scan budget. The two corrections and final scoring cost
\[
 4\cdot16{,}384 + 4\cdot9{,}728 + 32\cdot6{,}144 = 301{,}056
\]
inner products per query. Direct scoring can afford 9,408 keys. Correcting all eight heads at once leaves room for 5,312 fully scored keys. Each schedule therefore spends the same amount, but two rounds preserve 832 more positions for full scoring than one round. In one of the 31,212 decisions the single correction would leave fewer than 2,048 positions. The largest feasible initial width aligned to 64 was 16,128, allowing 2,056 positions at equal cost.

\tbl{tab:ci}{GLM-5.3 at equal work except for \ds{}. Errors (\%) are shown for each comparator. Differences subtract that comparator from dynamic two-round compensation (0.06174\% on prompts, 0.05378\% on histories). Wins favor the dynamic method. Differences and 95\% intervals are in percentage points.}{
\input{ci}}

The fixed order ranks heads using normalized residual variance averaged across training requests outside the target source, excluding common repositories and duplicate issues. The random order uses a fixed permutation per layer with seed $20261227+\ell$ for layer $\ell$. Neither changes the dynamic schedule's widths or head counts. For the calibration comparison in the same replay, historical rates beat the probe on 105 of 126 main requests and 10 of 30 histories. On histories the interval for the difference is $[+0.00423,+0.02434]$ percentage points.

\tbl{tab:protected}{Screened rows only, including all output layers that reuse a writing layer. Columns 3--5 give GLM main results and columns 6--8 give histories. Base and Protected are errors (\%) before and after protection at the same wide cutoff. Recall (\%) is for the protected variant. IDs are zero-based.}{
\input{names}}

Head 4 alone recovers most of the layer-2 improvement on histories. Conversely, the second protected head at layer 1 improves none of the 126 main inputs but helps all 30 histories. A fixed list derived on one kind of input need not retain its marginal value on another.

\clearpage

\input{residual}
\clearpage
\section{DeepSeek-V3.2 head allocation and transfer}
\label{app:ds}
LongBench v2 contributes twelve inputs in each of three ranges, $[64, 96)$, $[96, 128)$ and $[128, 160)$ units of 1,024 tokens. We cycle through the six domains within a range, using a fixed hash order within each domain. We also include 21 existing agent histories from six repositories. Seventeen end at the last model call and four at the last call before a recorded context compaction. The screened rows represent 78.77\% and 69.82\% of the two collections.

We first tested the same cap on both models. In the original three-width experiment the largest initial pool had 24,576 keys. We report the original limits here to show why a wider sweep was needed.
\subsection{Error targets and development overlap}
At 16,384 versus 6,000, error is lower on 27 of 36 LongBench v2 inputs and all 21 histories. At 24,576 versus 12,288 the counts fall to 17 and 2. The mean gap at this stricter target is $+0.07346$ and $+0.02572$ percentage points. Only 5 of 61 layers on LongBench v2 and 18 of 61 on histories have lower mean error. Excluding layers 0 through 2 raises the LongBench v2 requirement at the looser target to 24,576, since 16,384 gives 0.57204\% versus 0.55618\%.

Five LongBench v2 questions and two agent issues overlap the earlier 37-example diagnostic set. Five have identical token hashes. After removing all seven, the 16,384 and 6,000 errors are 0.55359\% versus 0.69349\% on 31 questions and 0.21203\% versus 0.31606\% on 19 histories. The original three widths miss the stricter target on both subsets. The larger grid is evaluated separately.

\input{diagnostics}
\clearpage

\clearpage
\input{precisionappendix}
\subsection{Reference effects at fixed FP8 scores}
\label{app:centering}
Holding FP8 selections fixed, we change only the target positions. PCLI++ is closest to the BF16 reference and farthest from native FP8 on each source (Figure~\ref{fig:referencepair}).

\pic{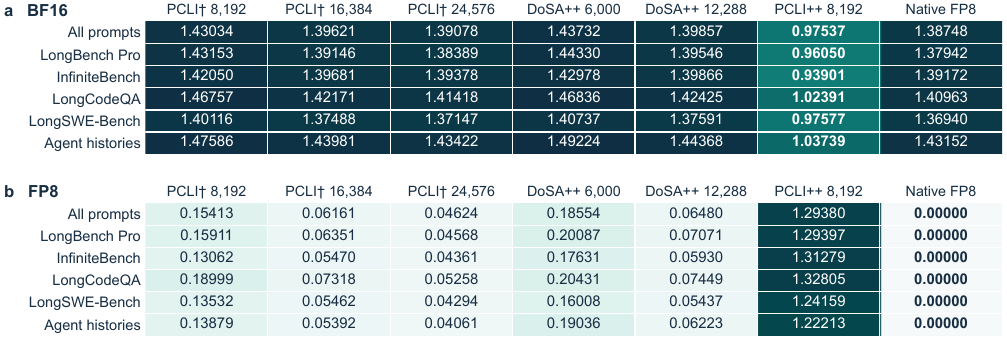}{fig:referencepair}{Identical FP8 selections evaluated against two references on the original grid. Color encodes mean output error on the same scale (0 to 1.5\%). The best value in each row is bold. The native FP8 selector matches itself exactly. Only PCLI++ uses centering in this sweep.}
The uncentered errors flatten near the gap between the two full scorers. On the main collection, increasing the initial width from 8,192 to 24,576 moves \pd{} from 1.43034\% to 1.39078\%, close to native FP8 at 1.38748\%. Centering at the smallest width lowers this error to 0.97537\%. Table~\ref{tab:rescan} isolates the change in full scoring.

\subsection{Restoring a window mean}
Let $b(i)$ index the nonoverlapping 512-position window containing key $i$. We take $\mu_{b(i)}$ from the preceding complete window and set $\mu_0=0$. In exact arithmetic
\[
 q^\top k_i=q^\top(k_i-\mu_{b(i)})+q^\top\mu_{b(i)}.
\]
In the FP8 implementation the first term uses an FP8 query and a quantized centered key. For the second term only, express both the query and the mean as a scaled FP8 approximation and a separately quantized residual. With scales absorbed into the symbols, the approximate score before rectification is
\[
 \widehat z_i=(q^{(0)})^\top\widehat{k_i-\mu_{b(i)}}+
 \sum_{a=0}^1\sum_{c=0}^1 (q^{(a)})^\top\mu_{b(i)}^{(c)}.
\]
The last four products are reused for keys in the same window. We apply the same decomposition in the BF16 control, rounding each component to BF16. The directly scored BF16 keys already have this representation. In contrast, the difference between two BF16 values can require additional significand bits. Centering acts before rectification, so the change cannot be implemented by adding a constant after combining the heads.

\clearpage
\input{energy}
\clearpage
\input{shared}

%% file: budgettables.tex
\section{Measured budget grids against native FP8}\label{app:frontiers}
The first column gives the initial width for our methods and the nonseed proposal target for \ds{}. Work is the ratio of summed index products. Error and recall are means over complete requests. All three are percentages. The full replay uses recomputed FP8 scores, with the native implementation supplying the reference. A dash in the seed row denotes an omitted proposal stage. The four extended settings relax the proposal cap.
\tbl{tab:gridglm}{GLM-5.3.}{
\renewcommand{\arraystretch}{1.02}
\begin{tabular*}{\linewidth}{@{\extracolsep{\fill}}lrrrrrr@{}}\toprule
&\multicolumn{3}{c}{Main collection}&\multicolumn{3}{c}{Agent histories}\\
\cmidrule(lr){2-4}\cmidrule(lr){5-7}
Setting & Work & Error & Recall & Work & Error & Recall\\\midrule
\pc{} 2,048&18.54&3.19016&90.9000&28.46&2.96136&92.3291\\
\pc{} 4,096&21.22&0.84012&99.1914&32.69&0.69212&99.3326\\
\pc{} 8,192&26.57&0.39127&99.7846&41.13&0.27750&99.8494\\
\pc{} 16,384&36.47&0.13627&99.9372&55.78&0.08391&99.9650\\
\pc{} 24,576&45.96&0.06969&99.9710&69.31&0.04443&99.9828\\
\pc{} 32,768&54.64&0.04970&99.9800&80.60&0.03592&99.9864\\
\pc{} 49,152&69.56&0.03901&99.9844&96.44&0.03364&99.9874\\
\pc{} 98,304&95.63&0.03646&99.9852&104.81&0.03340&99.9876\\
\midrule
\pd{} 4,096&25.89&0.51378&99.2899&38.67&0.49978&99.4317\\
\pd{} 6,144&26.50&0.25360&99.7736&39.64&0.23400&99.8403\\
\pd{} 8,192&27.33&0.15436&99.8985&40.87&0.13879&99.9317\\
\pd{} 12,288&28.93&0.08510&99.9592&43.27&0.07443&99.9717\\
\pd{} 16,384&30.49&0.06174&99.9734&45.60&0.05395&99.9803\\
\pd{} 24,576&33.46&0.04632&99.9806&50.00&0.04055&99.9847\\
\pd{} 32,768&36.09&0.04161&99.9825&53.59&0.03697&99.9857\\
\pd{} 49,152&40.48&0.03878&99.9837&58.60&0.03526&99.9862\\
\pd{} 65,536&43.84&0.03802&99.9840&61.02&0.03504&99.9862\\
\pd{} 98,304&47.94&0.03766&99.9843&61.56&0.03501&99.9862\\
\midrule
Seeds alone (--)&27.95&66.42129&45.1880&43.64&53.59345&55.5016\\
\ds{} 512&32.53&7.57511&67.4364&48.90&7.05756&74.2288\\
\ds{} 2,048&34.59&1.62438&96.2248&51.84&1.65397&97.0100\\
\ds{} 4,096&37.17&0.39257&99.6068&55.35&0.41265&99.6635\\
\ds{} 6,000&39.50&0.18545&99.8793&58.45&0.19107&99.8939\\
\ds{} 8,192&42.12&0.10935&99.9474&61.87&0.11032&99.9538\\
\ds{} 12,288&46.89&0.06485&99.9754&67.91&0.06285&99.9790\\
\ds{} 16,384&51.49&0.05071&99.9815&73.53&0.04752&99.9845\\
\midrule
Extended 24,576&60.06&0.04147&99.9843&83.20&0.03766&99.9869\\
Extended 32,768&67.72&0.03864&99.9849&90.79&0.03487&99.9874\\
Extended 49,152&80.20&0.03700&99.9852&100.14&0.03355&99.9876\\
Extended 98,304&99.05&0.03645&99.9852&104.05&0.03340&99.9876\\
\midrule Full replay&100.00&0.03644&99.9852&100.00&0.03340&99.9876\\
\bottomrule
\end{tabular*}}

\pic{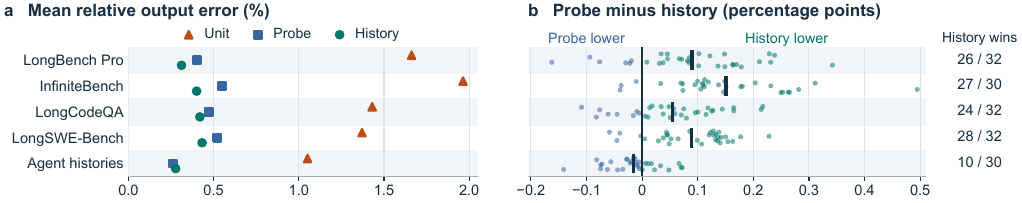}{fig:calibration}{GLM-5.3 calibration at 8,192 candidates with full reranking. (a) Unit sets $p_h=1$, Probe samples 64 prefix keys and History uses earlier shortlists. (b) Each point pairs the same request under Probe and History. Vertical ticks mark mean differences. Wins count requests with lower error under History. Probes have the lower mean on agent histories.}
\clearpage
\subsection{Extending the same grid to DeepSeek-V3.2}
At the widest setting the full single-pass reranker approaches the recomputed full scan. Progressive selection still discards candidates at the intermediate cuts. Its curve can therefore end above the recomputation error even when the initial width exceeds the number of visible keys.
\tbl{tab:gridds}{DeepSeek-V3.2.}{
\renewcommand{\arraystretch}{1.02}
\begin{tabular*}{\linewidth}{@{\extracolsep{\fill}}lrrrrrr@{}}\toprule
&\multicolumn{3}{c}{LongBench v2}&\multicolumn{3}{c}{Agent histories}\\
\cmidrule(lr){2-4}\cmidrule(lr){5-7}
Setting & Work & Error & Recall & Work & Error & Recall\\\midrule
\pc{} 2,048&18.86&5.55579&79.3845&27.57&3.80903&86.0892\\
\pc{} 4,096&21.73&2.59505&93.8695&31.64&1.47348&97.3926\\
\pc{} 8,192&27.49&1.01223&98.4175&39.79&0.52704&99.5370\\
\pc{} 16,384&38.05&0.36669&99.7125&53.99&0.17174&99.9038\\
\pc{} 24,576&48.14&0.19762&99.9104&67.14&0.08729&99.9587\\
\pc{} 32,768&57.28&0.12224&99.9559&78.18&0.05661&99.9747\\
\pc{} 49,152&72.73&0.06970&99.9765&93.98&0.03403&99.9837\\
\pc{} 98,304&97.95&0.03318&99.9835&103.38&0.02495&99.9863\\
\midrule
\pd{} 4,096&22.20&2.40872&91.8925&31.87&1.38720&96.7790\\
\pd{} 6,144&22.65&1.72945&93.9141&32.66&0.87865&98.3054\\
\pd{} 8,192&23.36&1.29145&95.4409&33.77&0.61165&99.0369\\
\pd{} 12,288&24.81&0.80957&97.2400&35.96&0.35146&99.6172\\
\pd{} 16,384&26.23&0.55690&98.2328&38.09&0.22891&99.8102\\
\pd{} 24,576&28.95&0.30407&99.2348&42.15&0.12185&99.9301\\
\pd{} 32,768&31.24&0.18982&99.6601&45.32&0.08124&99.9612\\
\pd{} 49,152&34.81&0.10306&99.9146&49.63&0.05114&99.9771\\
\pd{} 65,536&37.36&0.07818&99.9518&51.79&0.04339&99.9802\\
\pd{} 98,304&40.10&0.06383&99.9684&52.37&0.04210&99.9807\\
\midrule
Seeds alone (--)&30.46&62.84217&49.9046&43.51&54.85196&55.0129\\
\ds{} 512&34.10&7.63465&68.7079&47.74&6.41672&72.6369\\
\ds{} 2,048&36.62&2.54160&93.0624&50.78&1.60000&95.2980\\
\ds{} 4,096&39.80&1.14330&98.2408&54.48&0.60096&99.1163\\
\ds{} 6,000&42.63&0.68957&99.2465&57.71&0.32926&99.6756\\
\ds{} 8,192&45.78&0.43819&99.6466&61.23&0.19454&99.8622\\
\ds{} 12,288&51.39&0.23111&99.8776&67.36&0.09640&99.9521\\
\ds{} 16,384&56.67&0.14374&99.9412&72.95&0.06041&99.9729\\
\midrule
Extended 24,576&66.21&0.07447&99.9731&82.51&0.03546&99.9833\\
Extended 32,768&74.57&0.05036&99.9801&90.09&0.02840&99.9855\\
Extended 49,152&87.43&0.03617&99.9830&99.48&0.02535&99.9862\\
Extended 98,304&101.50&0.03161&99.9836&103.10&0.02495&99.9863\\
\midrule Full replay&100.00&0.03146&99.9836&100.00&0.02495&99.9863\\
\bottomrule
\end{tabular*}}

%% file: targetsummary.tex
\clearpage
\subsection{Matching the native FP8 target within each source}
We minimize work over the measured widths for each method separately. The target in each row is the mean error of \ds{} on that same input collection. We do not optimize a separate width for each request. The main GLM row pools the four rows below it. All models include the first three output layers.

\tbl{tab:sourcecost}{Expanded sweep at the 12,288-proposal target. Work is the percentage of full causal scoring. Saving is the relative reduction in work of the cheapest qualifying \pd{} setting compared with \ds{}.}{
\begin{tabular*}{\linewidth}{@{\extracolsep{\fill}}lrrrrrr@{}}\toprule
&\multicolumn{2}{c}{\ds{}}&\multicolumn{3}{c}{\pd{}}&\\
\cmidrule(lr){2-3}\cmidrule(lr){4-6}
Source&Work&Error&Width&Work&Error&Saving\\\midrule
\multicolumn{7}{l}{\emph{GLM-5.3}}\\
Main collection &46.89&0.06485&16,384&30.49&0.06174&34.99\%\\
LongBench Pro &50.38&0.07066&16,384&32.17&0.06369&36.14\%\\
InfiniteBench &41.12&0.05929&16,384&26.73&0.05478&35.00\%\\
LongCodeQA &46.60&0.07463&16,384&30.06&0.07327&35.48\%\\
LongSWE-Bench &53.71&0.05446&24,576&39.31&0.04305&26.80\%\\
Agent histories &67.91&0.06285&16,384&45.60&0.05395&32.85\%\\\midrule
\multicolumn{7}{l}{\emph{DeepSeek-V3.2}}\\
LongBench v2 &51.39&0.23111&32,768&31.24&0.18982&39.22\%\\
Agent histories &67.36&0.09640&32,768&45.32&0.08124&32.72\%\\\bottomrule
\end{tabular*}}
At 16,384 on LongSWE-Bench, the paired error difference is $+0.00031$ percentage points, with a 95\% interval of $[-0.00069,+0.00126]$. We apply the same numerical cutoff despite the small magnitude of the difference. This forces a jump to the next available width. A denser sweep could reduce the cost of meeting the target.

\subsection{Paired differences on the expanded sweep}
\input{expandedci}
We hold the configurations fixed in the paired resamples. The intervals describe variation between requests or repositories at the chosen widths. They do not account for the selection of a width on the same data. Performance at a preassigned error tolerance on a new collection remains an open question.

%% file: expandedci.tex
\tbl{tab:expci}{Paired comparison with \ds{} at 12,288. Lower counts inputs with lower error. Differences and intervals are in percentage points, with the resampling protocol of Appendix~\ref{app:paired}.}{
\renewcommand{\arraystretch}{1.02}
\begin{tabular*}{\linewidth}{@{\extracolsep{\fill}}llrrr@{}}\toprule
Source & Policy & Lower & $\Delta$ & 95\% interval \\\midrule
GLM main & \pd{} 16,384 & 84/126 & $-0.00311$ & $[-0.00433,-0.00193]$\\
GLM histories & \pd{} 16,384 & 28/30 & $-0.00890$ & $[-0.01053,-0.00564]$\\
LongBench v2 & \pd{} 32,768 & 27/36 & $-0.04129$ & $[-0.06157,-0.01922]$\\
DeepSeek histories & \pd{} 32,768 & 19/21 & $-0.01516$ & $[-0.01847,-0.00762]$\\
\bottomrule
\end{tabular*}}

%% file: transfer.tex
\subsection{Held-out width selection}
\label{app:held}
For each static source or repository, we choose the least costly width meeting the mean \ds{} target at 12,288 proposals on the remaining sources or repositories in that collection. We score this choice on the held-out group. The selected width is constant across folds within each row.
\tbl{tab:held}{Width transfer within each collection. The last two columns pool held-out requests with equal weight. A fold qualifies if its own mean error is at most the target on that fold.}{
\begin{tabular*}{\linewidth}{@{\extracolsep{\fill}}llrrrr@{}}\toprule
Collection & Policy & Width & Qualifying folds & Error (\%) & Target (\%)\\\midrule
GLM static & \pd{} &16,384&3/4&0.06174&0.06485\\
GLM histories & \pd{} &16,384&7/7&0.05395&0.06285\\
DeepSeek histories & \pd{} &32,768&5/6&0.08124&0.09640\\
\bottomrule
\end{tabular*}}
This test holds out groups for width selection only. It does not remove their influence on the design of the policies.

\pic{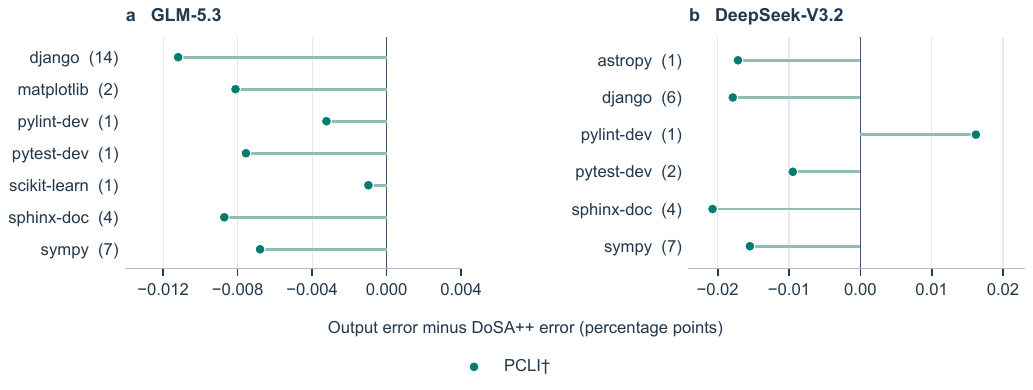}{fig:transfer}{Held-out agent histories. Each row is a repository group with its request count in parentheses. Points left of zero favor \pd{} over \ds{} at 12,288 proposals. The panels use different horizontal scales.}

On DeepSeek, the two largest groups are Django and SymPy. Their mean error differences favor \pd{} by 0.01788 and 0.01548 percentage points, respectively. The single Pylint request exceeds its target by 0.01620 points. A lower pooled mean therefore does not guarantee an improvement on a new repository.

%% file: paired.tex
\begin{tabular*}{\linewidth}{@{\extracolsep{\fill}}lrrrrrr@{}}\toprule
Group & Count & \pd{} & DoSA++ & $\Delta$ & 95\% interval & Wins \\
\midrule
Main collection & 126 & 0.06161 & 0.06480 & $-$0.00319 & [$-$0.00451, $-$0.00200] & 88 \\
LongBench Pro & 32 & 0.06351 & 0.07071 & $-$0.00720 & [$-$0.01047, $-$0.00430] & 27 \\
InfiniteBench & 30 & 0.05470 & 0.05930 & $-$0.00460 & [$-$0.00653, $-$0.00281] & 26 \\
LongCodeQA & 32 & 0.07318 & 0.07449 & $-$0.00131 & [$-$0.00258, 0.00003] & 20 \\
LongSWE-Bench & 32 & 0.05462 & 0.05437 & 0.00025 & [$-$0.00081, 0.00113] & 15 \\
SWE-bench Verified & 30 & 0.05392 & 0.06223 & $-$0.00831 & [$-$0.00983, $-$0.00513] & 27 \\
\midrule
64--96 Ki & 28 & 0.04657 & 0.04895 & $-$0.00238 & [$-$0.00345, $-$0.00138] & 22 \\
96--128 Ki & 57 & 0.06013 & 0.06392 & $-$0.00379 & [$-$0.00591, $-$0.00199] & 38 \\
$\geq$128 Ki & 41 & 0.07393 & 0.07685 & $-$0.00292 & [$-$0.00506, $-$0.00098] & 28 \\
\bottomrule\end{tabular*}

%% file: tails.tex
\begin{tabular*}{\linewidth}{@{\extracolsep{\fill}}llrrrrrr@{}}\toprule
Group & Setting & Mean & Median & P90 & P95 & P99 & Max \\
\midrule
Main & \pd{} 8,192 & 0.15413 & 0.13735 & 0.23026 & 0.26992 & 0.42024 & 0.61621 \\
 & \pd{} 16,384 & 0.06161 & 0.05516 & 0.08830 & 0.10297 & 0.16329 & 0.23395 \\
 & \pd{} 24,576 & 0.04624 & 0.04389 & 0.06181 & 0.06887 & 0.09483 & 0.12687 \\
 & DoSA++ 6,000 & 0.18554 & 0.17349 & 0.25886 & 0.27208 & 0.44552 & 0.54887 \\
 & DoSA++ 12,288 & 0.06480 & 0.05786 & 0.09015 & 0.10300 & 0.16991 & 0.22930 \\
\midrule
Histories & \pd{} 8,192 & 0.13879 & 0.13321 & 0.17440 & 0.21402 & 0.25922 & 0.27589 \\
 & \pd{} 16,384 & 0.05392 & 0.05181 & 0.06995 & 0.08196 & 0.09835 & 0.10439 \\
 & \pd{} 24,576 & 0.04061 & 0.03946 & 0.05086 & 0.05852 & 0.06351 & 0.06526 \\
 & DoSA++ 6,000 & 0.19036 & 0.18211 & 0.24914 & 0.27397 & 0.30518 & 0.30973 \\
 & DoSA++ 12,288 & 0.06223 & 0.05899 & 0.08372 & 0.10151 & 0.10981 & 0.11094 \\
\bottomrule\end{tabular*}

%% file: ci.tex
\begin{tabular*}{\linewidth}{@{\extracolsep{\fill}}llrrrrrr@{}}\toprule
Group & Comparator & Error & Wins & Inputs & Difference & Lower & Upper \\
\midrule
Main & Direct & 0.13413 & 126 & 126 & $-$0.07238 & $-$0.08358 & $-$0.06332 \\
 & One round & 0.06753 & 126 & 126 & $-$0.00579 & $-$0.00630 & $-$0.00527 \\
 & Fixed & 0.06324 & 71 & 126 & $-$0.00149 & $-$0.00252 & $-$0.00048 \\
 & Random & 0.17986 & 126 & 126 & $-$0.11812 & $-$0.13215 & $-$0.10649 \\
 & DoSA++ & 0.06490 & 88 & 126 & $-$0.00315 & $-$0.00441 & $-$0.00198 \\
\midrule
Histories & Direct & 0.13864 & 30 & 30 & $-$0.08487 & $-$0.09386 & $-$0.07713 \\
 & One round & 0.05813 & 30 & 30 & $-$0.00435 & $-$0.00461 & $-$0.00371 \\
 & Fixed & 0.05599 & 28 & 30 & $-$0.00221 & $-$0.00348 & $-$0.00145 \\
 & Random & 0.18085 & 30 & 30 & $-$0.12707 & $-$0.13923 & $-$0.11764 \\
 & DoSA++ & 0.06257 & 28 & 30 & $-$0.00879 & $-$0.01029 & $-$0.00626 \\
\bottomrule\end{tabular*}

%% file: names.tex
\begin{tabular*}{\linewidth}{@{\extracolsep{\fill}}llrrrrrr@{}}\toprule
&&\multicolumn{3}{c}{Main collection} & \multicolumn{3}{c}{Agent histories}\\\cmidrule(lr){3-5}\cmidrule(lr){6-8}
Layer & Head IDs & Base & Protected & Recall & Base & Protected & Recall \\
\midrule
0 & 1 & 0.05498 & 0.02686 & 99.9858 & 0.08384 & 0.07410 & 99.8903 \\
 & 1, 4 & 0.05498 & 0.02678 & 99.9859 & 0.08384 & 0.07480 & 99.8902 \\
\midrule
1 & 14 & 0.28772 & 0.28772 & 99.8767 & 0.32244 & 0.30326 & 99.8771 \\
 & 14, 31 & 0.28772 & 0.28772 & 99.8767 & 0.32244 & 0.30075 & 99.8793 \\
\midrule
2 & 21 & 0.51571 & 0.28588 & 99.9049 & 0.19032 & 0.15926 & 99.9582 \\
 & 21, 4 & 0.51571 & 0.14409 & 99.9605 & 0.19032 & 0.14469 & 99.9635 \\
 & 21, 4, 20, 2 & 0.51571 & 0.13002 & 99.9661 & 0.19032 & 0.14365 & 99.9637 \\
 & 4 & 0.51571 & 0.20794 & 99.9292 & 0.19032 & 0.14760 & 99.9624 \\
\midrule
66 & 8 & 0.03746 & 0.02202 & 99.9879 & 0.04561 & 0.02489 & 99.9888 \\
\midrule
70 & 12 & 0.07117 & 0.03395 & 99.9872 & 0.06167 & 0.03243 & 99.9878 \\
 & 12, 29 & 0.07117 & 0.02561 & 99.9881 & 0.06167 & 0.02929 & 99.9881 \\
\bottomrule\end{tabular*}

%% file: residual.tex
\clearpage
\subsection{Direct selection and reranking with LISA and RISA}
\label{app:risa}
RISA gives lower mean error than LISA at every shared width but spends more work on the initial scan. Direct selection takes the first 2,048 positions. Reranking scores a longer prefix of the same list with all 32 heads before selecting 2,048. LISA and LISA$^\dagger$ use these two strategies with a linear score \citep{lisa}. RISA \citep{resmisa} makes the decision directly after restoring seven nonlinear terms. We also test reranking its proposals.

\pic{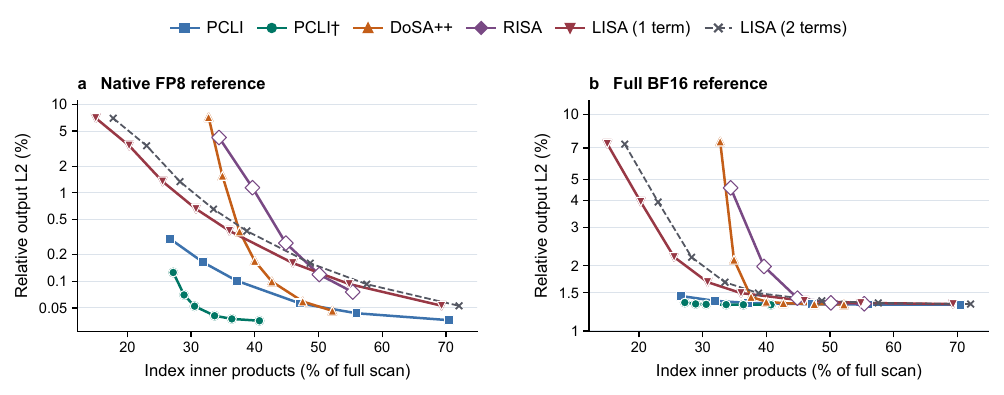}{fig:risa}{GLM-5.3 on 20 requests. The first LISA and RISA points use direct selection. Subsequent points use full reranking. Crosses split the linear query into two FP8 terms. Lines connect nondominated settings within each series. Only the reference changes between panels.}

\tbl{tab:risa}{Equal shortlist sizes. Work is relative to full causal scoring. Recall measures overlap with the native FP8 selection. The final columns give relative attention output error against each reference. All metrics are percentages.}{
\input{risa-direct}}

We use the first four requests per source in the interleaved GLM queue (66,621 to 213,372 tokens). All selectors share a new capture with RoPE and no additional rotation. Screening covers 1,589,248 of 2,032,779 queries. The initial block and incomplete tail retain native FP8 selection and count toward both work and error.

\clearpage
\subsection{Aggregate and per-request computation limits}
Following LISA's 32-head kernel (v0.1.0a6), we encode the signed fold and its residual as two FP8 terms with separate power-of-two scales. Our one-term variant uses the row maximum magnitude divided by 448 as its scale. Both use exact top-$b$ selection in place of the sampled threshold.

For a prefix of length $V$, let $m_j,M_j$ denote the coordinate-wise key extrema in visible block $j$. RISA ranks heads by $|w_h|\max_j[(-q_h)_+^\top M_j-(q_h)_+^\top m_j]_+$. With the top $r$ heads $A$ and block length $B$, the score and work are
\[
 \widehat{s}_i=\left(\sum_h w_h q_h\right)^\top k_i+\sum_{h\in A}w_h[-q_h^\top k_i]_+,
 \qquad W=(1+r)V+2H\lceil V/B\rceil .
\]
We use the authors' 32-head routing and folding routines at revision \texttt{1afefa8}, with BF16 effective gates, an FP8 fold, $r=7$ and $B=1,024$. A partial block ends at the query. The released two-term LISA fold costs $2V$ products and our one-term variant costs $V$. Each reranker adds $H\min(b,V)$ products. The replay gathers from a shared FP8 score matrix and charges each method for the products it would compute independently.

\tbl{tab:risa-cap}{Work ceilings set by RISA. Each method uses one fixed setting on all 20 inputs. Parentheses count FP8 terms. The left comparison limits total work. Over counts individual requests exceeding their RISA cost. The right comparison allows no violations. Dashes indicate no feasible setting. Work and native FP8 error are percentages.}{
\input{risa-budget}}

We select the widest feasible setting using only costs. Both PCLI grids use initial widths 8,192, 12,288, 16,384, 24,576, 32,768 and 49,152. LISA$^\dagger$ also includes 4,096. Table~\ref{tab:risa} lists the RISA grid. The \ds{} targets are 512, 2,048, 4,096, 6,000, 8,192, 12,288 and 16,384 nonseed proposals. We charge for the seeds and the actual union. Discrete settings can leave work unused.

At the lowest limit, \pd{} fits the total but exceeds the per-request cap on 16 inputs. Both LISA variants can afford reranking on every input. The cheaper one-term fold can retain twice as many keys and reduces mean error from 3.409\% to 1.344\%.

At the highest total limit, \pd{} uses fewer products and yields lower FP8 error on all 20 requests than each alternative selected in Table~\ref{tab:risa-cap}. Against reranked RISA the mean difference is $-0.03977$ percentage points (95\% interval $[-0.05539,-0.02492]$, 20,000 paired resamples within source at fixed settings). Even if RISA reused all seven residual products, its work would fall to 50.78\% and the same \pd{} setting would still fit every request.

%% file: risa-direct.tex
\begin{tabular*}{\linewidth}{@{\extracolsep{\fill}}llrrrr@{}}
\toprule
Selector & Retained & Work & Recall & FP8 error & BF16 error \\
\midrule
LISA (2 terms) & 2,048 & 17.77 & 82.9553 & 6.98656 & 7.29291 \\
LISA (1 term) & 2,048 & 15.03 & 82.8747 & 7.01047 & 7.31644 \\
RISA & 2,048 & 34.39 & 88.3651 & 4.22073 & 4.58362 \\
\midrule
LISA$^\dagger$ (2 terms) & 4,096 & 23.01 & 94.9123 & 3.40899 & 3.93917 \\
LISA$^\dagger$ (1 term) & 4,096 & 20.27 & 94.8787 & 3.41988 & 3.94719 \\
RISA + rerank & 4,096 & 39.63 & 98.2798 & 1.14441 & 1.98515 \\
\midrule
LISA$^\dagger$ (2 terms) & 8,192 & 28.26 & 98.6851 & 1.33926 & 2.19042 \\
LISA$^\dagger$ (1 term) & 8,192 & 25.52 & 98.6776 & 1.34438 & 2.19430 \\
RISA + rerank & 8,192 & 44.88 & 99.7621 & 0.26948 & 1.41640 \\
\midrule
LISA$^\dagger$ (2 terms) & 12,288 & 33.51 & 99.4886 & 0.65525 & 1.67784 \\
LISA$^\dagger$ (1 term) & 12,288 & 30.76 & 99.4855 & 0.65833 & 1.68007 \\
RISA + rerank & 12,288 & 50.12 & 99.9295 & 0.11915 & 1.34814 \\
\midrule
LISA$^\dagger$ (2 terms) & 16,384 & 38.75 & 99.7586 & 0.36997 & 1.49408 \\
LISA$^\dagger$ (1 term) & 16,384 & 36.01 & 99.7571 & 0.37180 & 1.49528 \\
RISA + rerank & 16,384 & 55.37 & 99.9665 & 0.07555 & 1.33424 \\
\midrule
Recomputed full FP8 scan & All & 100.00 & 99.9863 & 0.03370 & 1.31988 \\
\bottomrule
\end{tabular*}

%% file: risa-budget.tex
\begin{tabular*}{\linewidth}{@{\extracolsep{\fill}}rlrrrrrrr@{}}
\toprule
&& \multicolumn{4}{c}{Total work constrained} & \multicolumn{3}{c}{Every request constrained}\\
\cmidrule(lr){3-6}\cmidrule(lr){7-9}
Cap & Method & Width & Work & Error & Over & Width & Work & Error\\
\midrule
34.39 & LISA$^\dagger$ (2) & 12,288 & 33.51 & 0.65525 & 16 & 4,096 & 23.01 & 3.40899 \\
34.39 & LISA$^\dagger$ (1) & 12,288 & 30.76 & 0.65833 & 12 & 8,192 & 25.52 & 1.34438 \\
34.39 & RISA & 2,048 & 34.39 & 4.22073 & 0 & 2,048 & 34.39 & 4.22073 \\
34.39 & \pc{} & 12,288 & 31.91 & 0.16357 & 16 & --- & --- & --- \\
34.39 & \pd{} & 24,576 & 33.69 & 0.04080 & 16 & --- & --- & --- \\
34.39 & \ds{} & 512 & 32.75 & 7.16630 & 16 & --- & --- & --- \\
\midrule
44.88 & LISA$^\dagger$ (2) & 16,384 & 38.75 & 0.36997 & 10 & 12,288 & 33.51 & 0.65525 \\
44.88 & LISA$^\dagger$ (1) & 16,384 & 36.01 & 0.37180 & 0 & 16,384 & 36.01 & 0.37180 \\
44.88 & RISA + rerank & 8,192 & 44.88 & 0.26948 & 0 & 8,192 & 44.88 & 0.26948 \\
44.88 & \pc{} & 16,384 & 37.15 & 0.10141 & 10 & 12,288 & 31.91 & 0.16357 \\
44.88 & \pd{} & 49,152 & 40.73 & 0.03579 & 12 & 32,768 & 36.40 & 0.03754 \\
44.88 & \ds{} & 8,192 & 42.68 & 0.09928 & 16 & 2,048 & 34.92 & 1.55809 \\
\midrule
55.37 & LISA$^\dagger$ (2) & 24,576 & 48.70 & 0.16003 & 0 & 24,576 & 48.70 & 0.16003 \\
55.37 & LISA$^\dagger$ (1) & 32,768 & 54.83 & 0.09299 & 16 & 24,576 & 45.96 & 0.16081 \\
55.37 & RISA + rerank & 16,384 & 55.37 & 0.07555 & 0 & 16,384 & 55.37 & 0.07555 \\
55.37 & \pc{} & 24,576 & 47.10 & 0.05618 & 0 & 24,576 & 47.10 & 0.05618 \\
55.37 & \pd{} & 49,152 & 40.73 & 0.03579 & 0 & 49,152 & 40.73 & 0.03579 \\
55.37 & \ds{} & 16,384 & 52.17 & 0.04636 & 13 & 12,288 & 47.53 & 0.05907 \\
\bottomrule
\end{tabular*}

%% file: diagnostics.tex
\pic{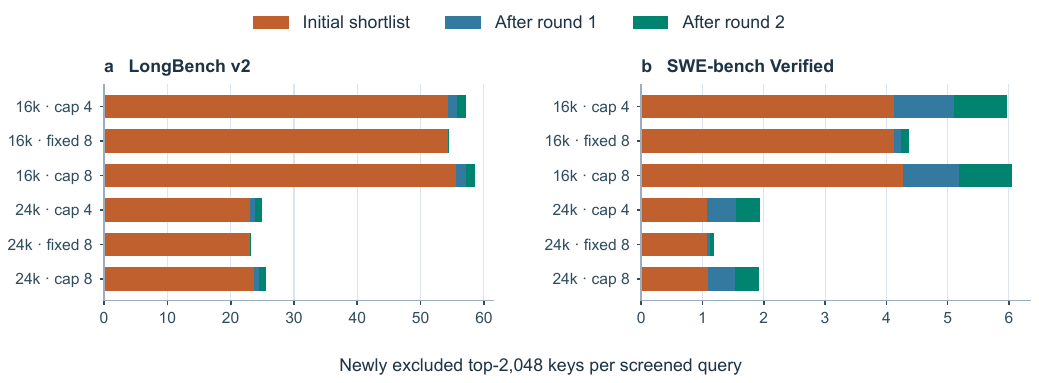}{fig:cuts}{Newly lost keys from the recomputed FP8 top 2,048 per screened query at layers 3--60 of the expanded sweep. Each key is counted at its first exclusion. The two initial widths are 16,384 and 24,576. Fixed 8 evaluates eight heads at each of the original two cuts. Cap 8 allows both widths to change.}

\tbl{tab:initial}{DeepSeek-V3.2 operating points in Figure~\ref{fig:ds}c,f. Work and error are percentages. Fixed 8 keeps the original pool widths. Cap 8 recomputes them under the larger head cap.}{
\begin{tabular*}{\linewidth}{@{\extracolsep{\fill}}llrrrr@{}}\toprule
&&\multicolumn{2}{c}{LongBench v2}&\multicolumn{2}{c}{Histories}\\
\cmidrule(lr){3-4}\cmidrule(lr){5-6}
Width & Heads & Work & Error & Work & Error\\\midrule
24,576 & Cap 4 &28.95&0.30407&42.15&0.12185\\
24,576 & Cap 8 &28.53&0.30591&41.28&0.12176\\
24,576 & Fixed 8 &32.51&0.24317&46.69&0.08578\\
32,768 & Cap 4 &31.24&0.18982&45.32&0.08124\\\bottomrule
\end{tabular*}}
\clearpage
\subsection{Head counts and initial selection errors}\label{app:diagnostics}
\pic{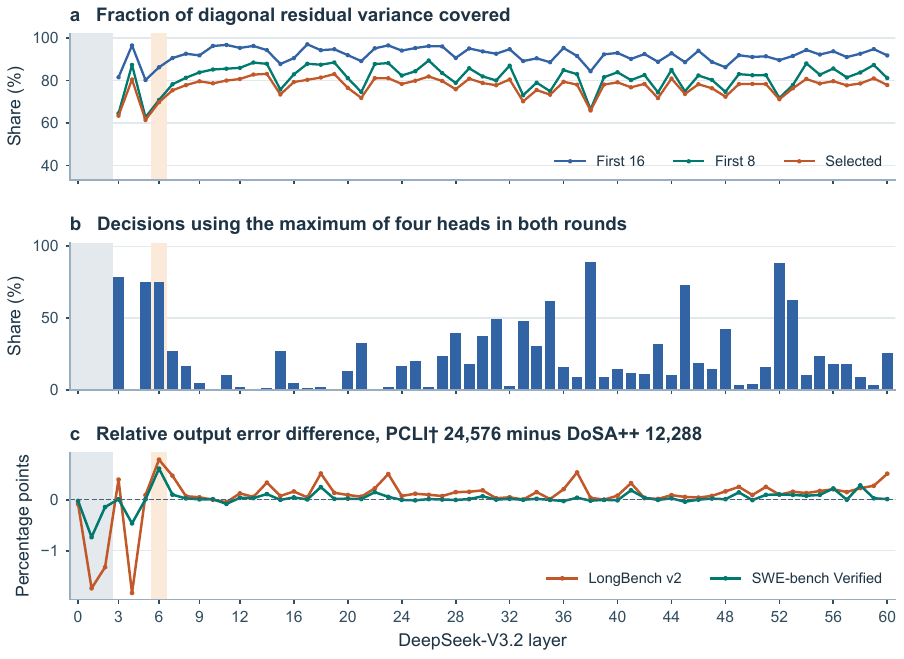}{fig:profile}{DeepSeek-V3.2 at 24,576 in the original sweep. The first two panels summarize scheduling decisions across both collections. The third compares output errors with \ds{} at 12,288. The shaded first three layers use the special policy and have no adaptive rounds. Layer 6 has the largest excess output error.}
\input{headstats}
\clearpage
\subsection{Head allocation at fixed and adaptive widths}
\pic{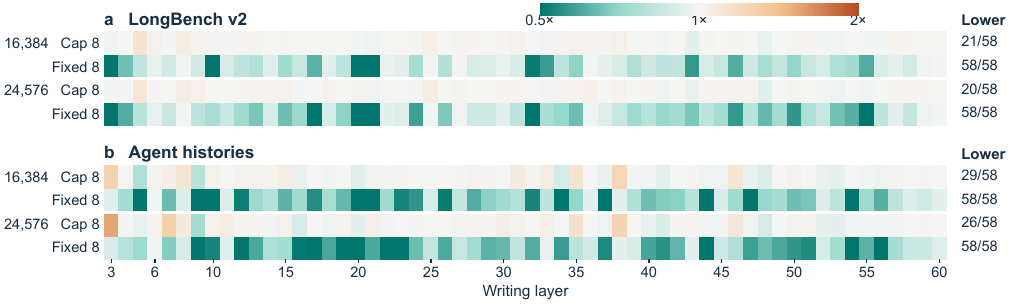}{fig:count}{DeepSeek-V3.2 in the expanded sweep. Colors give the ratio of mean output error to the cap-four schedule at the same initial width, clipped to $[0.5,2]$ on a logarithmic scale. Lower counts improved layers. The first three layers share a separate policy.}
Forcing eight heads per round while retaining the cap-four widths reduces error at all 58 later layers in both collections. Allowing the larger cap to change the widths as well improves only 20 layers on LongBench v2 at 24,576. The extra work of fixed groups buys a consistent reduction across layers, yet the wider initial pool in Table~\ref{tab:initial} achieves lower aggregate error at lower cost.
\subsection{Decoupling head selection and candidate widths}
We replay the same 57 inputs in a separate pass. For each initial width, we derive two schedules from one observed state, with caps of four and eight heads per round. We cross the head identities and counts from one schedule with the widths from the other. The two fixed-count controls use the original widths and history. In the independent control each round corrects eight heads and feeds its own final survivors to the next segment. Its widths follow the cap-four rule on that state.
\tbl{tab:cross}{DeepSeek-V3.2 factorial comparison. Work, error and recall are percentages. The first six rows in each group share a state. The last row changes the subsequent feedback.}{
\renewcommand{\arraystretch}{1.02}
\begin{tabular*}{\linewidth}{@{\extracolsep{\fill}}lrrrrrr@{}}\toprule
&\multicolumn{3}{c}{LongBench v2}&\multicolumn{3}{c}{Agent histories}\\
\cmidrule(lr){2-4}\cmidrule(lr){5-7}
Heads / width policy & Work & Error & Recall & Work & Error & Recall\\\midrule
\multicolumn{7}{l}{\emph{Initial pool of 16,384 keys}}\\
Cap 4 / cap 4&26.23&0.55637&98.2342&38.09&0.22806&99.8115\\
Cap 8 / cap 4&26.47&0.55122&98.2393&38.56&0.22248&99.8170\\
Cap 4 / cap 8&25.67&0.57177&98.2177&37.01&0.24344&99.7954\\
Cap 8 / cap 8&25.90&0.55967&98.2314&37.46&0.23172&99.8088\\
Fixed 4 + 4 / cap 4&26.73&0.50106&98.2939&38.58&0.19967&99.8379\\
Fixed 8 + 8 / cap 4&28.64&0.46957&98.3240&41.18&0.17137&99.8589\\
Independent 8 + 8&28.67&0.48401&98.2006&41.22&0.16978&99.8532\\
\midrule
\multicolumn{7}{l}{\emph{Initial pool of 24,576 keys}}\\
Cap 4 / cap 4&28.95&0.30415&99.2357&42.16&0.12142&99.9309\\
Cap 8 / cap 4&29.24&0.30172&99.2377&42.75&0.11849&99.9327\\
Cap 4 / cap 8&28.17&0.31250&99.2296&40.62&0.12955&99.9251\\
Cap 8 / cap 8&28.46&0.30647&99.2347&41.19&0.12344&99.9297\\
Fixed 4 + 4 / cap 4&29.73&0.26230&99.2753&42.93&0.10135&99.9443\\
Fixed 8 + 8 / cap 4&32.51&0.24279&99.2905&46.69&0.08550&99.9524\\
Independent 8 + 8&32.56&0.25220&99.2019&46.76&0.08415&99.9511\\
\bottomrule
\end{tabular*}}

\clearpage
\subsection{When can a segment skip corrections?}
This ablation replaces the fixed layer exceptions and the two-round rule with a scheduler that can also restore heads before the first cut. We fix widths at 28,672, 12,288 and 8,192. The scheduler makes a fresh decision for each segment using the last completed segment and the running activation rates. It has no persistent requirement to restore a head.

\paragraph{Boundary observations.}
At the end of a completed segment we use one query from each of eight disjoint strata, one per parallel rank. With ranks $r=0,\ldots,7$, the one-based offset in the observed segment is $1024(r+1)-7+r$. We score each observed query with all heads on its own prefix. We charge $H\sum_v v$ additional products over the visible lengths of these eight queries, including the observations used for initialization. We give no discount for overlap with reranking. No output from main attention enters the controller.

We update $p_h$ from the final candidate pools on these queries, using the highest 8,192 positions under the full score at initialization. For each query we center the residuals of Eq.~\eqref{eq:residual} over ranks 1,537 through 2,560 under the full score. Averaging the resulting covariance matrices gives $\Sigma$. For the current set of uncorrected heads $U$, we prioritize the head maximizing
\[
 G(h\mid U)=2\sum_{j\in U}\Sigma_{hj}-\Sigma_{hh}.
\]
The gain is the decrease in variance of the sum of the remaining residuals. We remove that head from $U$ and recompute the gains. We form an ordered list even if a gain is negative, since the controller may select a prefix that stops before this head.

\paragraph{Predicting misses at the next cut.}
Let $b_j$ be a planned width at cut $j\in\{0,1,2\}$. For a sample query with visible length $v$ we use the surrogate width
\[
 m_j(v)=\min\left(v,\max\left(K,\left\lfloor\frac{v b_j}{s+B}\right\rfloor\right)\right).
\]
For this prediction we form the linear score from the observed head products before requantizing the fold. After restoring the first $d$ ordered heads on the observed prefix, count members of the full top-$K$ whose approximate score is no greater than the score at rank $m_j(v)+1$. Ties count as at risk. A cut that covers every visible key contributes zero. These counts model the marginal risk of each cut on the original prefix. They may count the same key more than once.

For counts $(c,a,b)$ the controller estimates risk by summing those counts at depths $(c,c+a,c+a+b)$ and averaging over the eight observations. Each count is between zero and four, with total at most eight. The controller first minimizes the excess over one estimated miss per query and then minimizes
\[
 (1+c) C_s(s+B)+a C_s(b_0)+b C_s(b_1)+H C_s(b_2).
\]
Remaining ties favor fewer predicted misses and then lexicographically smaller counts. For initial width $b_0$, we round $3b_0/7$ and $2b_0/7$ down to multiples of 512 for the next cuts, with floors of 3,072 and 2,048 respectively.

\pic{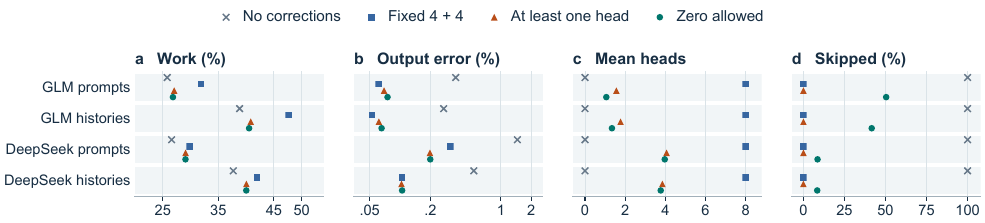}{fig:skip}{Four interventions share the observations of the policy that allows zero corrections. Fixed restores four heads at each later cut. We show index work, error on a log scale, mean heads across the three cuts and the fraction of decisions with no corrections. All policies pay the same observation cost.}
On GLM-5.3, the unconstrained schedule skips all corrections in 50.4\% of decisions on prompts. Requiring at least one reduces mean error from 0.07518\% to 0.06947\% while adding 0.23 percentage points of full work. On LongBench v2 the scheduler skips only 8.6\% of decisions. The fixed four-plus-four schedule uses more heads yet has higher error than the unconstrained schedule. These comparisons isolate the current decision under common feedback.

%% file: headstats.tex
\tbl{tab:concentration}{Original 16,384 sweep. The first three numerical columns after the decision count give the percentage of summed individual residual variances explained by the largest entries. The final column reports how often both rounds reached their four-head cap.}{
\begin{tabular*}{\linewidth}{@{\extracolsep{\fill}}lrrrrr@{}}\toprule
Model & Decisions & Top 4 & Top 8 & Top 16 & Both capped \\ \midrule
GLM-5.3 &31,212&60.9&79.6&94.0&40.3\\
DeepSeek-V3.2 &31,552&65.9&80.5&91.5&26.2\\ \bottomrule
\end{tabular*}}
The concentration measure ignores cross-head covariances and the distance between keys near the cutoff. A high fraction need not imply high recall. It also averages over layers with quite different profiles. At layer 6 of DeepSeek the first eight heads cover only 68.3\% and both rounds hit their caps on 79.0\% of decisions.

When the initial width increases to 24,576 on LongBench v2, the same layer loses 70.35 target keys per screened query at the first cut. Both later cuts together lose 3.48 more. On histories the corresponding losses are 8.75 and 2.42. This localizes the problem before increasing the number of corrections.

%% file: precisionappendix.tex
\section{Scoring precision with a fixed BF16 reference}
\label{app:precisions}
The precision experiments change the index operands, keeping the reference rule fixed. In both passes a full scorer uses the post-RoPE BF16 queries and keys before FP8 conversion, with FP32 accumulation. The model follows its FP8 forward trajectory. Each candidate selector is compared only with the reference from its own pass. All 156 token sequences and the boundaries of all screened segments agree between passes.

\subsection{FP8 index scoring}
\tbl{tab:fpgrid}{Full requests with native FP8 fallback. Work, relative output error and recall are percentages. Work is normalized to full causal scoring. The target of \ds{} is the nonseed proposal count.}{
\input{fp8precision}}
The linear control folds signed queries using unit slopes and directly selects the final positions. Our implementation of the two-component fold uses the same slopes, splits the folded query into a leading component and a residual, and reranks 8,192 candidates. Reranking follows LISA$^\dagger$ \citep{lisa}. The two FP8 components follow the released 32-head kernel. We label the control by its scoring rule to distinguish it from an evaluation of the authors' software.

The first block and incomplete tail retain the positions used in the original FP8 service. Thus a full FP8 selector has nonzero error against the BF16 reference even on these rows. It has zero error by definition in the separate native-fidelity study. The 8,192 setting of PCLI++ improves on \ds{} at 12,288 on all 126 main requests and all 30 histories. The paired 95\% intervals for the differences in percentage points are $[-0.43626,-0.41062]$ and $[-0.42160,-0.39330]$ respectively.

The 8,192 policy meets the 12,288-proposal target separately on all four static sources. The savings are 40.99\% on LongBench Pro, 39.19\% on InfiniteBench, 40.17\% on LongCodeQA and 38.30\% on LongSWE-Bench. Since we did not evaluate a smaller PCLI++ pool, these figures do not locate its continuous optimum.

Only PCLI++ uses centering in this sweep. The savings above combine changes to the key representation and to the selector. For a comparison with the same preprocessing on both sides, see Table~\ref{tab:shared}.

\clearpage
\subsection{BF16 index scoring}
\pic{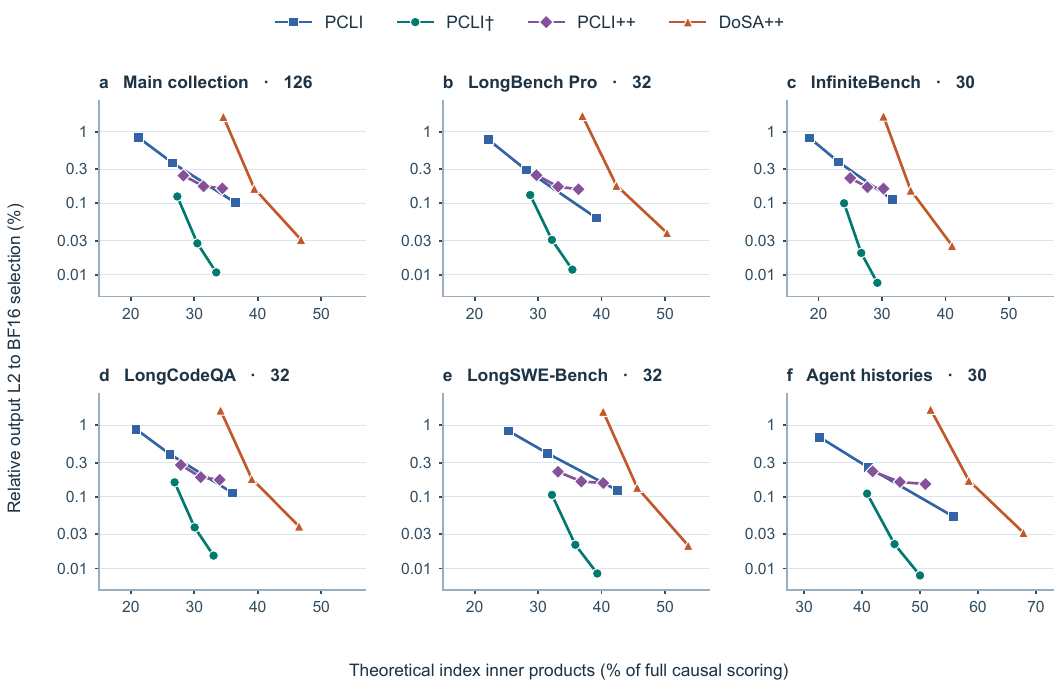}{fig:bfscore}{GLM-5.3 with BF16 index operands, FP32 accumulation and BF16 fallback. The reference uses full BF16 scores as in Figure~\ref{fig:main}. The vertical axis is logarithmic. The uncentered progressive policy now improves on the centered policy at each shared initial width.}
\tbl{tab:bfgrid}{Full requests with BF16 index scoring. The controls and units match Table~\ref{tab:fpgrid}. The total number of inner products is aggregated across requests before normalization.}{
\input{bf16precision}}
\clearpage
\subsection{Paired centering intervention}
\pic{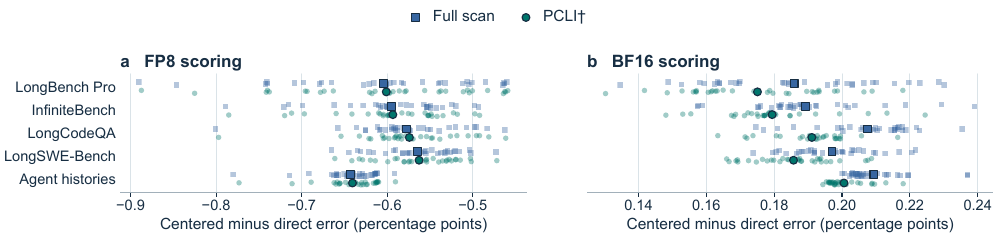}{fig:interaction}{Effect of centering on every screened request, grouped by source. Each light point is the change in mean output error for one request. Outlined points show source means. Both the full scan and \pd{} at 16,384 use BF16 selection as the reference. The panels have different scales.}
\tbl{tab:centeringcontrol}{Output errors on screened rows only, relative to full BF16 selection. Full retains every visible key. Sparse begins with 16,384 keys and follows the progressive schedule. Lower counts requests with a smaller error after centering.}{
\begin{tabular*}{\linewidth}{@{\extracolsep{\fill}}llrrrrrr@{}}\toprule
&&\multicolumn{3}{c}{Main collection}&\multicolumn{3}{c}{Agent histories}\\
\cmidrule(lr){3-5}\cmidrule(lr){6-8}
Scoring & Pool & Direct & Centered & Lower & Direct & Centered & Lower\\\midrule
FP8 & Full &1.47574&0.89055&126/126&1.59090&0.94777&30/30\\
& Sparse &1.48656&0.90386&126/126&1.60251&0.96188&30/30\\
BF16 & Full &0.00000&0.19497&0/126&0.00000&0.20938&0/30\\
& Sparse &0.03434&0.21720&0/126&0.03094&0.23152&0/30\\\bottomrule
\end{tabular*}}
Relative to a full uncentered FP8 scan on these rows, sparse PCLI++ reduces the mean error by 38.75\% on the main collection and 39.54\% on histories. The dense intervention establishes a change in the same direction with no pruning. A small remaining difference between centered full and sparse scoring does not give an additive decomposition of the norm.

Across the three BF16 scoring jobs we verified all 156 input hashes, 198,072 rank-level path records and 91,962 block--layer records. We checked the BF16 operand and FP32 accumulation instructions in each of 19 compiled scoring paths per job. The independent direct BF16 scan reproduced the reference sets on all screened queries. Final reranking in replay indexes the scores of a full scan for each candidate. Work estimates count only the requested products.

\tbl{tab:rescan}{Independent GLM interventions. Each pair gives the relative output error (\%) against one reference. The full-scan controls use the original path outside the screened region.}{
\begin{tabular*}{\linewidth}{@{\extracolsep{\fill}}lrrrr@{}}\toprule
&\multicolumn{2}{c}{Native FP8}&\multicolumn{2}{c}{Before quantization}\\
\cmidrule(lr){2-3}\cmidrule(lr){4-5}
Selector &Main &Histories &Main &Histories\\\midrule
Recomputed FP8 full scan &0.03644&0.03340&1.38765&1.43097\\
Centered FP8 full scan &1.25384&1.17953&0.92267&0.98422\\
\bottomrule\end{tabular*}}

The native and recomputed FP8 paths share quantized operands but differ in reduction and selection. In the independent run, adding progressive selection at 16,384 to the centered scorer gives 0.93336\% on prompts and 0.99419\% on histories against BF16. Most of the gain appears before any pruning.

\clearpage
\subsection{Per-source error targets under BF16 scoring}
\tbl{tab:bfsource}{BF16 scoring with BF16 fallback. Width is the least expensive qualifying initial width of \pd{} among the three tested settings. Saving is relative to the theoretical index products of \ds{} at 12,288. Lower compares \pd{} at a fixed width of 16,384 with that baseline.}{
\begin{tabular*}{\linewidth}{@{\extracolsep{\fill}}lrrrrrr@{}}\toprule
Source & \ds{} & \pd{} 16,384 & \pd{} 24,576 & Lower & Width & Saving\\\midrule
Main collection&0.03109&0.02759&0.01085&83/126&16,384&34.88\%\\
LongBench Pro&0.03865&0.03087&0.01183&26/32&16,384&36.04\%\\
InfiniteBench&0.02563&0.02026&0.00776&27/30&16,384&34.87\%\\
LongCodeQA&0.03883&0.03738&0.01511&17/32&16,384&35.38\%\\
LongSWE-Bench&0.02092&0.02139&0.00851&13/32&24,576&26.70\%\\
Agent histories&0.03154&0.02185&0.00798&29/30&16,384&32.80\%\\\bottomrule
\end{tabular*}}
At the common 16,384 setting the paired error difference on LongSWE-Bench is $+0.00047$ percentage points, with a 95\% interval of $[-0.00076,+0.00153]$. It misses the mean target under the same strict comparison used for all other sources. For the main collection and histories the respective intervals are $[-0.00491,-0.00220]$ and $[-0.01093,-0.00678]$. The intervals describe variability at a fixed width. They do not adjust for searching the grid.

\subsection{Native and recomputed reference selections}
\label{app:native}
\par\noindent\begin{minipage}{\textwidth}\centering\includegraphics[width=.78\linewidth]{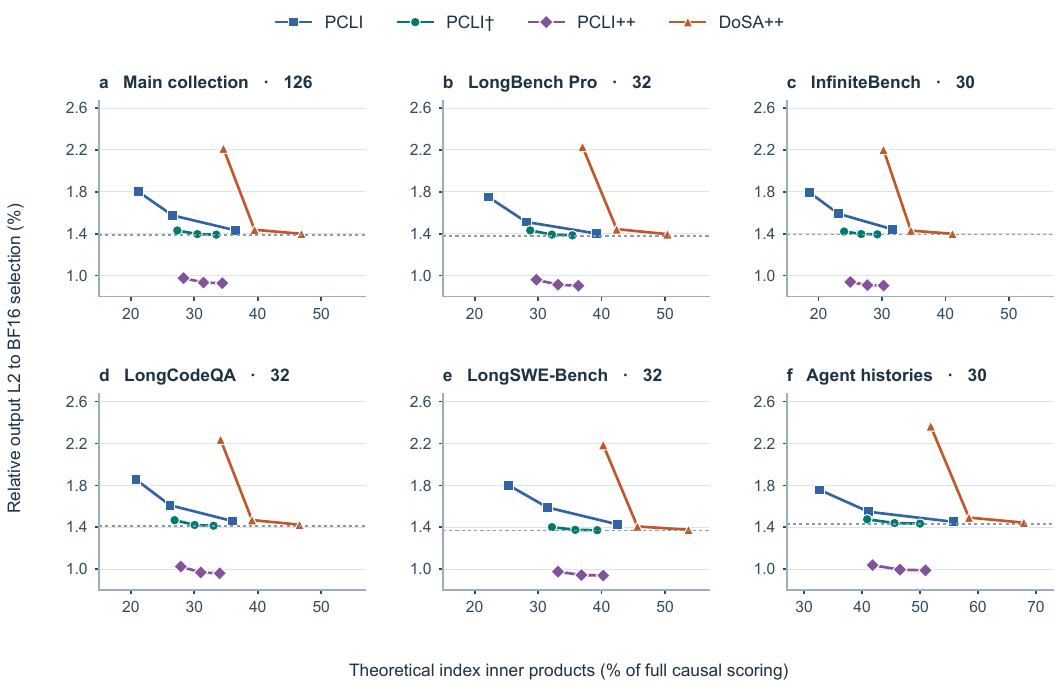}\makeatletter\def\@captype{figure}\makeatother\caption{FP8 scoring against full BF16 selection on GLM-5.3. The gray line is full native FP8 selection. This three-width sweep compares both scheduling and representation. It cannot locate a minimum below the smallest tested point or establish convergence.}\label{fig:main}\end{minipage}
\clearpage

%% file: fp8precision.tex
\renewcommand{\arraystretch}{1.02}
\begin{tabular*}{\linewidth}{@{\extracolsep{\fill}}lrrrrrr@{}}\toprule
&\multicolumn{3}{c}{Main collection}&\multicolumn{3}{c}{Agent histories}\\
\cmidrule(lr){2-4}\cmidrule(lr){5-7}
Setting &Work &Error &Recall &Work &Error &Recall\\\midrule
Linear&15.82&7.91179&79.8202&24.12&7.32169&82.0846\\
Two-component fold&28.43&2.45653&93.0456&41.21&2.06615&93.6251\\
\midrule
\pc{} 4,096&21.22&1.79963&93.5410&32.69&1.75660&93.8311\\
\pc{} 8,192&26.57&1.57496&93.7763&41.13&1.54752&94.0458\\
\pc{} 16,384&36.47&1.43226&93.8458&55.78&1.45176&94.1038\\
\midrule
\pd{} 8,192&27.33&1.43034&93.8329&40.87&1.47586&94.0936\\
\pd{} 16,384&30.48&1.39621&93.8616&45.59&1.43981&94.1124\\
\pd{} 24,576&33.46&1.39078&93.8646&49.99&1.43422&94.1142\\
\midrule
PCLI++ 8,192&28.30&0.97537&96.9529&41.81&1.03739&96.8400\\
PCLI++ 16,384&31.45&0.93327&96.9886&46.54&0.99452&96.8629\\
PCLI++ 24,576&34.42&0.92665&96.9921&50.94&0.98775&96.8650\\
\midrule
\ds{} 2,048&34.59&2.21467&92.1812&51.84&2.36598&92.7941\\
\ds{} 6,000&39.50&1.43732&93.8315&58.44&1.49224&94.0832\\
\ds{} 12,288&46.89&1.39857&93.8634&67.91&1.44368&94.1126\\
\bottomrule\end{tabular*}

%% file: bf16precision.tex
\renewcommand{\arraystretch}{1.02}
\begin{tabular*}{\linewidth}{@{\extracolsep{\fill}}lrrrrrr@{}}\toprule
&\multicolumn{3}{c}{Main collection}&\multicolumn{3}{c}{Agent histories}\\
\cmidrule(lr){2-4}\cmidrule(lr){5-7}
Setting &Work &Error &Recall &Work &Error &Recall\\\midrule
Linear&15.82&7.59592&81.5908&24.12&6.89631&84.1884\\
Two-component fold&28.43&1.59733&98.3858&41.21&1.04833&98.9594\\
\midrule
\pc{} 4,096&21.22&0.82504&99.2207&32.69&0.67887&99.3505\\
\pc{} 8,192&26.57&0.36663&99.8008&41.13&0.25581&99.8599\\
\pc{} 16,384&36.47&0.10232&99.9527&55.78&0.05290&99.9773\\
\midrule
\pd{} 8,192&27.33&0.12454&99.9135&40.86&0.11070&99.9435\\
\pd{} 16,384&30.49&0.02759&99.9877&45.59&0.02185&99.9923\\
\pd{} 24,576&33.46&0.01085&99.9951&49.99&0.00798&99.9968\\
\midrule
PCLI++ 8,192&28.30&0.24401&99.8109&41.81&0.22677&99.8559\\
PCLI++ 16,384&31.45&0.17265&99.8720&46.54&0.16103&99.8941\\
PCLI++ 24,576&34.42&0.16146&99.8774&50.93&0.15083&99.8974\\
\midrule
\ds{} 2,048&34.58&1.62128&96.2610&51.83&1.66260&97.0380\\
\ds{} 6,000&39.46&0.16088&99.8915&58.41&0.16921&99.9030\\
\ds{} 12,288&46.82&0.03109&99.9894&67.85&0.03154&99.9906\\
\bottomrule\end{tabular*}

%% file: energy.tex
\subsection{Where the FP8 key error enters the score}
\label{app:kenergy}
\pic{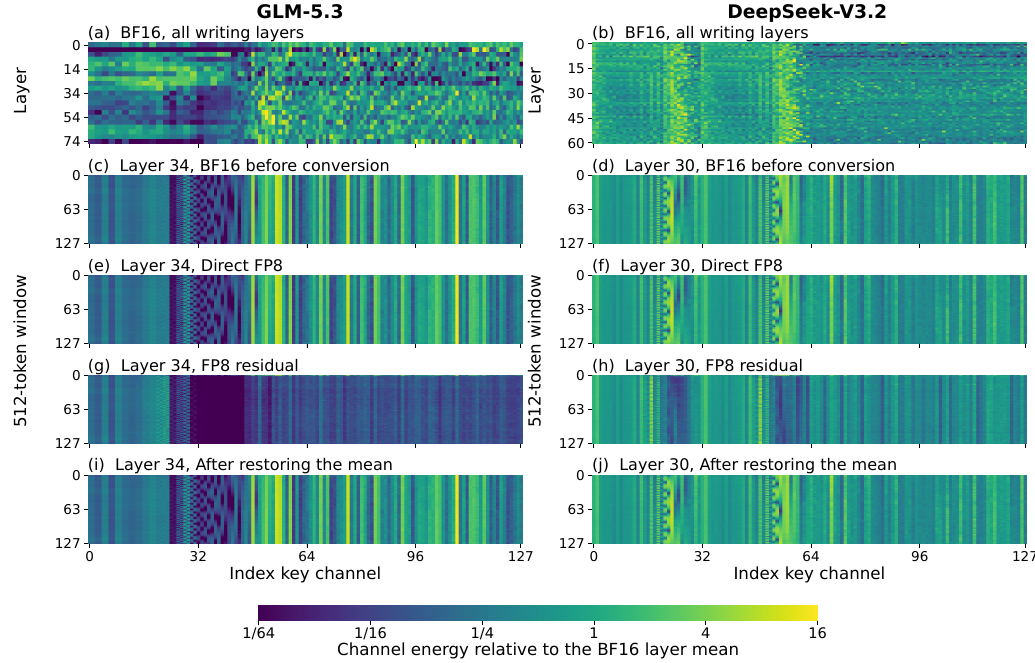}{fig:energy}{Index key channel energy after rotary position encoding. Channels follow their original order. Colors show the mean square divided by the layer's mean BF16 energy per channel, on a shared logarithmic scale. We normalize within each request before averaging. The first row includes every writing layer and every complete 512-token window. Subsequent rows follow the middle writer in depth over the first 128 windows. FP8 values include their scales. Reconstruction adds the two stored mean components to the residual.}

If an indexer uses BF16 operands during training, switching to FP8 at inference can change the selected keys even if the candidate set includes the entire prefix. We measure this conversion on the BF16 activations available before the cache write. Both deployed checkpoints have FP8 weights. The experiment cannot identify the training precision from the activation pattern or measure the error of converting an entire BF16 checkpoint.

Smoothing keys by subtracting a common offset can exploit the shift invariance of softmax \citep{sageattention}. Our means vary by window and the indexer applies a rectifier to each head. Write $r=k-\mu$, $\hat r=Q(r)$ and let $\widehat b$ denote the restored mean score. Before the rectifier, Eq.~\eqref{eq:center} gives
\[
  \hat z-z=(\tilde q-q)^\top r+\tilde q^\top(\hat r-r)+(\widehat b-q^\top\mu).
\]
A small residual reduces the scale of the first two error terms. The last term is common to the window and is evaluated with two components per operand. Omitting it can change which heads contribute to selection.

We take the first five requests in each model's queue, covering all five GLM sources and, for DeepSeek, four LongBench v2 prompts and one history. The top 16 channels carry 53.85\% of BF16 energy on GLM and 42.83\% on DeepSeek. Direct FP8 preserves 99.94\% of those channel identities on each model. The bands weaken in the residuals, which retain 30.91\% and 55.18\% of the original energy, respectively.

We average $\|\hat K-K\|_F/\|K\|_F$ over request--writer pairs using all complete windows. Restoring the means reduces key error from 2.523\% to 1.275\% on GLM and from 2.518\% to 1.864\% on DeepSeek. All 105 GLM and 305 DeepSeek pairs improve. The inputs differ across models, so the contrast is descriptive.

%% file: shared.tex
\subsection{Comparing selectors under the same key representation}
\label{app:shared}
\input{balanced}

We take the first 20 requests in the replay queue of each of the four prompt sources and the agent histories. These 100 requests are a balanced subset of the original 156. We pair the two encodings within each forward pass, recompute the feedback for each encoding, and hold the reference fixed. The first block and incomplete tail use the original service positions in both arms. The work estimate includes mean restoration. It excludes memory traffic, reductions and sorting.

At the reported widths, centering lowers the error of both \ds{} and \pd{} on every request. Comparing centered \pd{} to uncentered \ds{} gives a gap of $0.43889$ percentage points. Giving both selectors the same representation reduces the gap to $0.00353$ points. The paired difference (\pd{} minus \ds{}) has a 95\% bootstrap interval of $[-0.00448,-0.00277]$ points over 10,000 request resamples. The progressive selector has lower error on 20 of 20 LongBench Pro inputs, 19 of 20 InfiniteBench inputs, 20 of 20 LongCodeQA inputs, 16 of 20 LongSWE-Bench inputs and 19 of 20 histories. These widths compare two operating points. They do not establish dominance over all budgets.

\input{risa_center}

%% file: balanced.tex
\tbl{tab:shared}{GLM-5.3 on 100 paired requests. FP8 scoring against full BF16 selection. Width is the initial pool or, for \ds{}, the nonseed proposal target. Work is the percentage of full index products. Error is the mean relative attention output error (\%) over complete requests. Lower counts requests improved by centering.}{
\begin{tabular*}{\linewidth}{@{\extracolsep{\fill}}llrrrrr@{}}\toprule
&&\multicolumn{2}{c}{Direct FP8}&\multicolumn{2}{c}{Centered FP8}&\\
\cmidrule(lr){3-4}\cmidrule(lr){5-6}
Selector&Width&Work&Error&Work&Error&Lower\\\midrule
Full scan & All & 100.00 & 1.35519 & 100.75 & 0.91753 & 100/100\\
LISA & 2,048 & 18.10 & 7.45932 & 18.12 & 7.39407 & 95/100\\
LISA$^\dagger$ (two components) & 8,192 & 32.03 & 2.22136 & 32.81 & 1.89030 & 100/100\\
\ds{} & 6,000 & 44.83 & 1.40083 & 45.63 & 0.97500 & 100/100\\
\ds{} & 12,288 & 52.80 & 1.36415 & 53.58 & 0.92879 & 100/100\\
\pc{} & 8,192 & 30.62 & 1.50622 & 31.44 & 1.10504 & 100/100\\
\pd{} & 8,192 & 31.13 & 1.39027 & 32.09 & 0.96082 & 100/100\\
\pd{} & 16,384 & 34.74 & 1.36139 & 35.70 & 0.92526 & 100/100\\
\bottomrule\end{tabular*}}

%% file: risa_center.tex
\tbl{tab:allpairs}{Independent five-request check with RISA. Each entry is mean relative output error (\%) against the BF16 selector on complete requests from a single replay. Both encodings use the same routing rule and pool sizes within each row.}{
\begin{tabular*}{\linewidth}{@{\extracolsep{\fill}}llrrr@{}}
\toprule
Selector & Initial selection & Direct FP8 & Centered FP8 & Lower\\\midrule
Full scan & All keys & 1.19785 & 0.80963 & 5/5\\
LISA & Direct & 6.57076 & 6.51354 & 5/5\\
LISA$^\dagger$ (one component) & 8,192 & 1.75293 & 1.46474 & 5/5\\
LISA$^\dagger$ (two components) & 8,192 & 1.74859 & 1.46120 & 5/5\\
RISA & Direct & 4.12774 & 4.03435 & 5/5\\
RISA + reranking & 8,192 & 1.27335 & 0.89938 & 5/5\\
\ds{} & 12,288 proposals & 1.20744 & 0.82039 & 5/5\\
\pc{} & 8,192 & 1.28412 & 0.92340 & 5/5\\
\pd{} & 16,384 & 1.20220 & 0.81518 & 5/5\\
\bottomrule\end{tabular*}}

To include the seven-head residual control, we repeat the comparison on the first request of each GLM source with all methods in one pass. For centered RISA we compute block extrema on reconstructed keys and restore the corresponding offset in both the folded score and each selected head before its negative rectifier. We also restore the offset in the LISA folds, the \ds{} probes and proposals, and the PCLI feedback measurements. All rerankers use the same restored full scores. This small check tests the direction of the effect. We keep it separate from the larger replay because a new forward pass can change hidden states.